\documentclass[10pt,twocolumn,letterpaper]{article}

\usepackage[pagenumbers]{cvpr} 

\definecolor{cvprblue}{rgb}{0.21,0.49,0.74}
\usepackage[pagebackref,breaklinks,colorlinks,allcolors=cvprblue]{hyperref}

\def\confName{CVPR}
\def\confYear{2027}

\usepackage{booktabs}
\usepackage{multirow}
\usepackage{graphicx}
\usepackage{tabularx}
\usepackage{array}

\usepackage[table]{xcolor}
\definecolor{spikewamblue}{RGB}{230,242,255}

\title{SpikeWAM: Spike-Based World Action Model}

\author{Xiaoli Liu\textsuperscript{\rm 1,}\qquad\quad
Malu Zhang\textsuperscript{\rm 1,\thanks{Corresponding author.}}\\
\textsuperscript{\rm 1}School of Computer Science and Engineering, \\ University of Electronic Science and Technology of China\\
{\tt\small \{liuxiaoli0720\}@std.uestc.edu.cn \quad maluzhang@uestc.edu.cn} }

\begin{document}
\maketitle
\begin{abstract}
World action models (WAMs) connect future prediction with action generation, but dense computation limits their deployment on resource-constrained platforms. Spiking Neural Networks (SNNs) offer an energy-efficient alternative through sparse, spike-driven computation. To support embodied intelligence on edge devices, we propose \textbf{SpikeWAM}, the first SNN-based WAM, to our knowledge. Its shared Spiking Diffusion Transformer (SpikingDiT) combines bidirectional spiking attention and continuous readouts to jointly generate continuous actions and predict future visual latents. We introduce Flow-Parametric LIF (FP-LIF) neurons that adapt membrane retention and firing thresholds to flow time. Future visual supervision further improves policy learning. Experiments on robotic control benchmarks demonstrate that SpikeWAM significantly reduces energy consumption and computational cost while maintaining competitive performance. Humanoid simulations further show successful arm raising, walking, jogging, and basic dancing, demonstrating SpikeWAM’s potential for coordinated whole-body control.
\end{abstract}
    
\section{Introduction}
\label{sec:intro}

World action models (WAMs) provide a unified framework for anticipatory robotic control by jointly predicting future environmental changes and generating actions \cite{zhu2025unified,li2025unifiedvideoactionmodel,ye2026world}, enabling robots to relate action choices to their expected outcomes. However, many existing WAMs rely on large pretrained backbones, whose substantial model size and dense computation incur considerable memory overhead and inference latency, hindering deployment on resource-constrained platforms \cite{liao2026genie,ni2026gigaworld}. Recent studies address this challenge through lightweight designs based on latent-space prediction and compact architectures \cite{chen2026lawam,li2026light,yang2026lila}. Nevertheless, these approaches still rely on dense multiply–accumulate (MAC) operations \cite{you2020shiftaddnet,you2022shiftaddnas}, incurring recurring computational costs during closed-loop policy inference. Developing efficient WAMs for edge deployment therefore remains an important research direction.

\begin{figure}[t]
    \centering  
    \includegraphics[width=\linewidth]{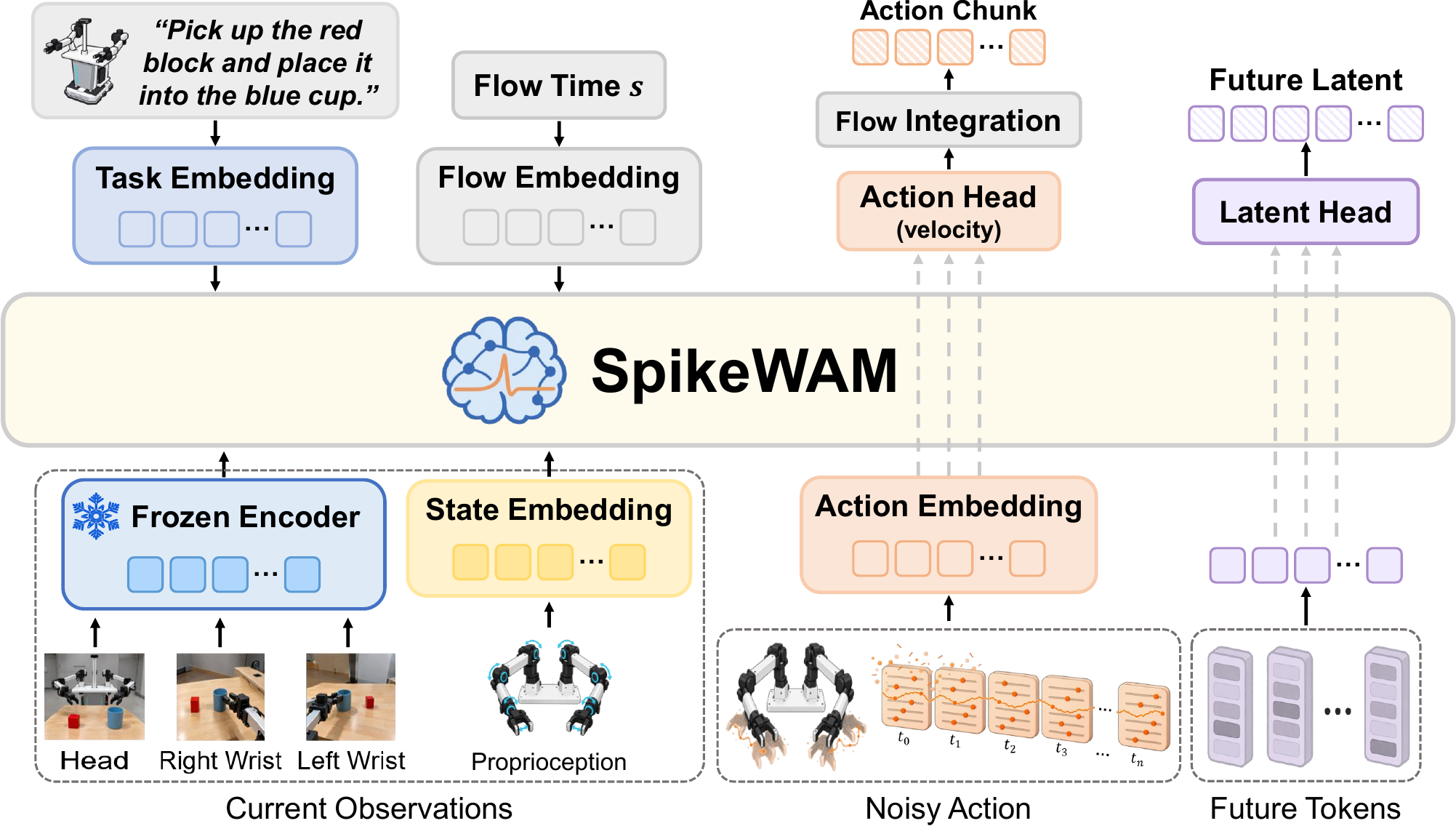}  
    \vspace{-5mm}
    \caption{Overview of SpikeWAM.}
    \label{fig:overview of spikewam}
    \vspace{-6mm}
\end{figure}

Spiking neural networks (SNNs) \cite{maass1997networks,gerstner2002spiking} offer a promising alternative for energy-efficient intelligence through brain-inspired dynamics and spike-driven computation \cite{chen2023hybrid}. Unlike artificial neural networks (ANNs) that rely on dense MAC operations \cite{you2020shiftaddnet,you2022shiftaddnas}, spiking neurons \cite{izhikevich2003simple} perform synaptic computation only when spikes arrive, replacing multiplications with sparse accumulate (AC) operations \cite{bouvier2019spiking,roy2019towards}. In 45-nm ASIC implementations \cite{you2020shiftaddnet}, an AC operation typically consumes only 1/5 to 1/10 of the energy required by a MAC operation, while neuromorphic chips \cite{davies2018loihi,akopyan2015truenorth,pei2019towards} can further exploit sparse spiking activity. These properties make SNNs a promising computational foundation for efficiently deploying WAMs on edge platforms.

\begin{figure*}[t]
    \centering  
    \includegraphics[width=\linewidth]{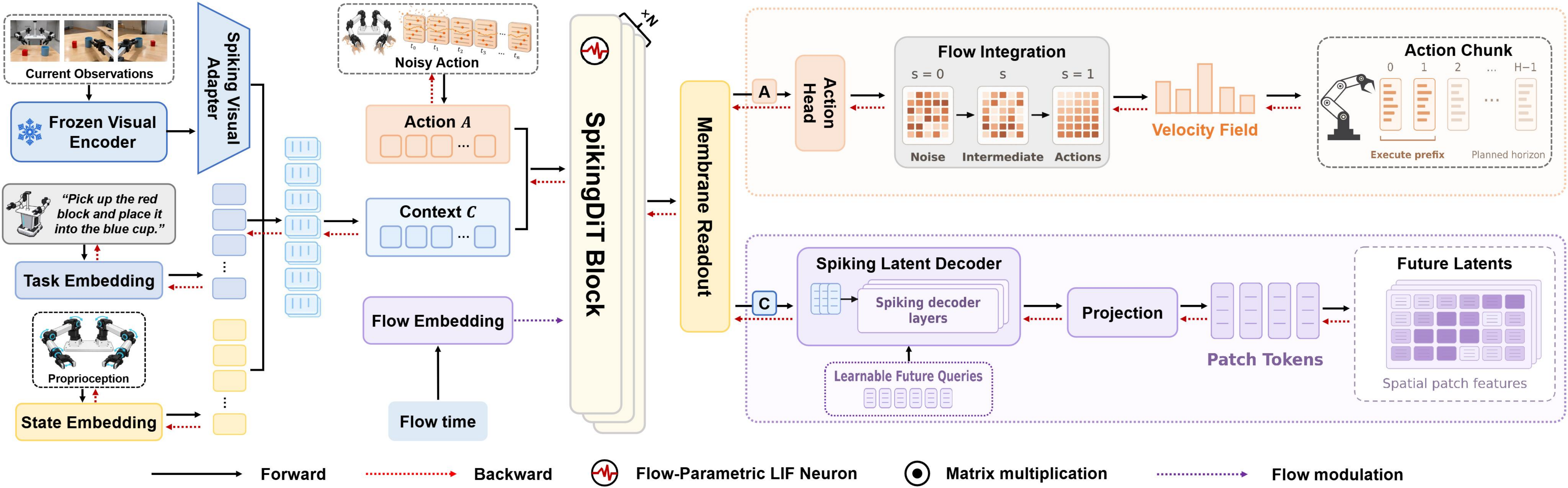}  
    \vspace{-5mm}
    \caption{Overall architecture of SpikeWAM.}
    \label{fig:main figure}
    \vspace{-5mm}
\end{figure*}

To combine these advantages, we propose SpikeWAM. To the best of our knowledge, it is the first WAM architecture built on SNNs. SpikeWAM unifies action generation and environmental prediction within a shared learning framework, using shared spiking representations to model the relationship between actions and future visual states. For each evaluation of the action velocity field, SpikingDiT runs for \(T\) spiking time-steps and aggregates the final-layer continuous residual states across these steps to support action generation and future visual prediction. Experiments demonstrate that SpikeWAM reduces computational cost and energy consumption while maintaining competitive performance, highlighting its potential for low-power, brain-inspired embodied intelligence. Our main contributions are summarized as follows:

\begin{itemize}
    \item We propose SpikeWAM, the first spiking world-action model, to our knowledge. Its shared SpikingDiT combines bidirectional spiking attention and continuous readouts to jointly generate continuous actions and predict future visual latents.
    \item We introduce Flow-Parametric LIF (FP-LIF) neurons that modulate membrane retention and firing thresholds using flow-time embeddings, explicitly linking neuronal dynamics to different action-generation stages.
    \item Experiments on LIBERO, RoboTwin 2.0, and Meta-World demonstrate competitive performance with ANN-based methods at substantially lower estimated energy consumption, while outperforming existing SNN-based methods in task success. Humanoid simulations further demonstrate applicability beyond manipulation.
\end{itemize}

\section{Related Works}
\label{sec:related works}

\textbf{Spiking Neural Networks.} With event-driven computation \cite{zhou2023computational}, SNNs offer a promising paradigm for energy-efficient computing on resource-constrained edge devices. Advances in training methods have enabled high-performance SNNs \cite{wu2018spatio}. Building on these advances, Spikformer \cite{zhouspikformer} introduced spiking self-attention, while SDT-V1/V2 \cite{yao2023spike,yaospike} reformulated self-attention using Hadamard products. Subsequent studies extended spiking Transformers to image classification \cite{yaospike,yao2023spike}, object detection \cite{yaospike,yao2025scaling}, and event-based tracking \cite{shan2026sdtrack}, highlighting their potential as general spiking backbones. SNNs have also made substantial progress in language modeling. SpikeGPT \cite{zhu2023spikegpt} demonstrated generative language modeling with directly trained SNNs. SpikeBERT \cite{lv2025spikebert} achieved performance comparable to BERT on language tasks through two-stage knowledge distillation. Together, these advances and recent progress in spiking robotic control \cite{song2026spikevla} provide a foundation for building SNN-based WAMs.

\textbf{World-Action Models.} World-action models \cite{wang2026worldactionmodelsfrontier,shen2026worldactionmodelssurvey} integrate future prediction with action generation to support anticipatory robotic control. UWM \cite{zhu2025unified} couples video and action diffusion within a unified Transformer, supporting policy learning and forward and inverse dynamics modeling. UVA \cite{li2025unifiedvideoactionmodel} learns joint video–action representations with separate decoders, enabling action inference without generating future videos. DreamZero \cite{ye2026world} builds on a pretrained video diffusion backbone to jointly model video and actions, improving generalization across tasks and embodiments. Recent work further emphasizes efficiency. LaWAM \cite{chen2026lawam} conditions action generation on predicted latent visual subgoals, avoiding pixel-space video reconstruction. Light-WAM \cite{li2026light} combines a compact video backbone with latent future supervision and single-pass action decoding. Building on latent world-action modeling, SpikeWAM introduces a shared spiking backbone with flow-parametric neuronal dynamics and bidirectional spiking self-attention, bringing sparse computation to joint action–future prediction.

\section{Preliminaries}
\label{sec: preliminaries}

\subsection{Spiking Neuron Model}

SNNs achieve spike-driven processing using nonlinear spiking neurons. The Leaky Integrate-and-Fire (LIF) model is a widely adopted mathematical abstract for spike-driven behavior, achieving a balance between biological plausibility and computational efficiency \citep{maass1997networks}. The dynamic model of LIF neuron is described as:
\begin{align}
    & H[t]=V[t-1]+\frac{1}{\tau}(X[t]-(V[t-1]-V_{reset})),  \\
    & S[t]=\Theta(H[t]-V_{th}),  \\
    & V[t]=H[t](1-S[t])+V_{reset}S[t], 
\end{align}
where \(\tau\) is the membrane time constant, and \(X[t]\) is the input current at time step \(t\). When the membrane potential \(H[t]\) exceeds the firing threshold \(V_{th}\), the spike neuron will trigger a spike \(S[t]\). \(\Theta(\cdot)\) is the Heaviside step function which equals \(1\) for \(v \ge 0\) and \(0\) otherwise. \(V[t]\) represents the membrane potential after the trigger event which equals \(H[t]\) if no spike is generated, and otherwise equals to the reset potential \(V_{reset}\).

\subsection{Spiking Self-Attention}

Spiking self-attention (SSA) models token interactions using binary query, key, and value representations without softmax normalization. For an input \(\mathbf X_T\in\mathbb R^{N\times d}\) at time-step \(T\), each attention head computes
\begin{equation}
    \mathbf R_T =
    \mathcal{SN}\!\left(
        \operatorname{Norm}(\mathbf X_T\mathbf W_R)
    \right),
    \qquad R\in\{Q,K,V\},
\end{equation}
where \(\mathbf W_R\) denotes a learnable projection, \(\operatorname{Norm}\) is a normalization layer, and \(\mathcal{SN}\) produces binary spikes. The resulting representations belong to \(\{0,1\}^{N\times d_h}\), where \(d_h\) is the head dimension. Information aggregation can then be expressed as
\begin{equation}
    \mathbf A_T =
    \mathcal{SN}\!\left(
        \gamma\,\mathbf Q_T
        \left(\mathbf K_T^{\top}\mathbf V_T\right)
    \right),
\end{equation}
with a scaling factor \(\gamma\). This associative formulation first aggregates key--value correlations
and then retrieves them through queries, avoiding an explicit token-to-token attention matrix. Binary projections further support sparse, spike-triggered accumulation.

\section{Methodology}

\subsection{Overall Architecture}

SpikeWAM jointly learns action generation and future visual prediction through a shared spiking backbone (\cref{fig:main figure}). At control-step \(t\), the model receives multi-view observations \(\mathbf O_t\), proprioceptive state \(\mathbf p_t\), and a language instruction \(g\). Frozen visual and text encoders extract perceptual and semantic features. Multi-layer visual features are fused and processed by a Spiking Visual Adapter, while instruction features and proprioception are projected to the backbone dimension. Together with learnable register tokens, they form the context
\begin{equation}
    \mathbf{C_t}=[\Phi_p(\mathbf{p_t});\mathbf{R_{\mathrm{reg}}};\Phi_g(g);\mathbf{V_t}],
\end{equation}
where \(\mathbf{V_t}\) denotes the adapted visual tokens.

At flow-time \(s\in[0,1]\), the noisy action chunk \(\mathbf A_{t,s}\) is projected into action tokens and concatenated with \(\mathbf C_t\). Based on the flow-time embedding \(\mathbf e_s\), SpikingDiT performs bidirectional action–context interaction over \(T\) internal spiking time-steps. Its continuous readouts are split into action and context representations, \(\mathbf H^A_{t,s}\) and \(\mathbf H^C_{t,s}\), yielding
\begin{equation}
\begin{aligned}
\hat{\mathbf v}_{t,s}
&=h_a(\mathbf H^A_{t,s}),\\
\hat{\mathbf Z}^{\mathrm{future}}_{t,s}
&=D_f(\mathbf Q_f,\mathbf H^C_{t,s}).
\end{aligned}
\end{equation}
where \(h_a\) predicts the action velocity field, while \(D_f\) uses independent learnable queries \(\mathbf Q_f\) to predict future visual latents from the updated context. The predicted velocity field transforms Gaussian noise into an action chunk, whose initial actions are executed before replanning.

\begin{figure}[t]
    \centering  
    \includegraphics[width=\linewidth]{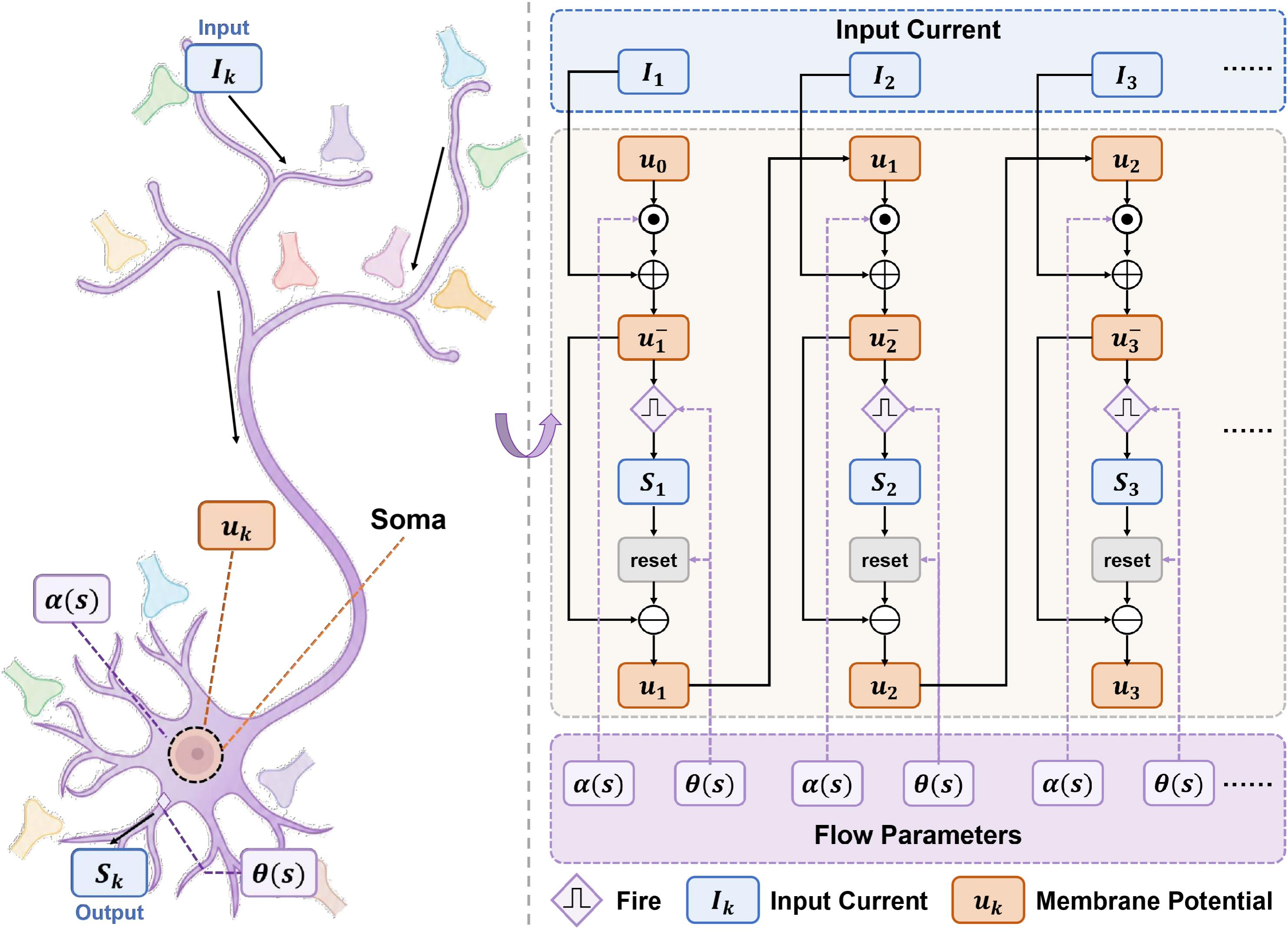}  
    \vspace{-5mm}
    \caption{Flow-Parametric Spiking Neuron. Left: a biological analogy of input integration and spike generation. Right: membrane dynamics unrolled over spiking time-steps.}
    \label{fig:neuron}
    \vspace{-5mm}
\end{figure}

\subsection{Flow-Parametric Spiking Neuron (FP-LIF)}

To adapt neuronal dynamics to different action-generation stages, we condition membrane retention and firing thresholds on the flow-time embedding \(\mathbf e_s\). For each feature channel, the flow-parameters are defined as
\begin{equation}
\begin{aligned}
\alpha(s)
&= \operatorname{clip}\!\left(
    \sigma\!\left(a+f_{\alpha}(\mathbf e_s)\right),
    \alpha_{\min},\alpha_{\max}
\right), \\
\theta(s)
&= \ln\!\left(
    1+\exp\!\left[b+f_{\theta}(\mathbf e_s)\right]
\right)+\varepsilon_{\theta}.
\end{aligned}
\label{eq:flow_conditioned_parameters}
\end{equation}

As illustrated in \cref{fig:neuron}, each internal step comprises integration, spike generation, and reset:
\begin{align}
H[k]
&= \alpha(s)V[k-1]+I[k], \\
S[k]
&= \Theta\!\left(H[k]-\theta(s)\right), \\
V[k]
&= H[k]-\theta(s)S[k].
\end{align}
where \(I[k]\) is the input current, \(H[k]\) and \(V[k]\) denote the pre-reset and post-reset membrane potentials, respectively, and \(S[k]\in\{0,1\}\) is the output spike. The soft-reset subtracts the firing threshold upon spike emission, preserving the residual membrane potential. Membrane states are initialized to zero at the start of each velocity-field evaluation. The flow-conditioned parameters depend on \(s\) and remain fixed across the internal spiking steps within each evaluation. During training, surrogate gradients are used for the binary threshold operation.

\subsection{Bidirectional Spiking Self-Attention}
\label{sec: bidirectional spiking self-attention}

We enable reciprocal information exchange between noisy action tokens and context tokens through bidirectional spiking self-attention (BSSA). At each spiking time-step, linear projections shared across both groups, followed by LayerNorm and FP-LIF, produce spiking queries, keys, and values. For one attention head, we denote these representations by \(\mathbf Q_G,\mathbf K_G,\mathbf V_G \in \{0,1\}^{N_G\times d_h}\), where \(G\in \{A,C\}\) indexes the action and context groups. Each group first accumulates its key–value associations:
\begin{equation}
\mathbf M_A=\mathbf K_A^\top\mathbf V_A,
\qquad
\mathbf M_C=\mathbf K_C^\top\mathbf V_C.
\end{equation}

Both groups then retrieve information from the combined associations:
\begin{equation}
\begin{aligned}
\mathbf Z_A=\frac{\mathbf Q_A(\mathbf M_A+\mathbf M_C)}
{\sqrt{d_h}},\
\mathbf Z_C=\frac{\mathbf Q_C(\mathbf M_C+\mathbf M_A)}
{\sqrt{d_h}}.
\end{aligned}
\end{equation}

The cross-group terms \(\mathbf Q_A\mathbf M_C\) and \(\mathbf Q_C\mathbf M_A\) allow actions to access contextual information and context to incorporate current action hypotheses, respectively. The remaining terms preserve within-group interactions. Group responses are restored to their original token positions, merged across heads, and passed through the output transformation before residual addition.

\begin{figure}[t]
    \centering  
    \includegraphics[width=\linewidth]{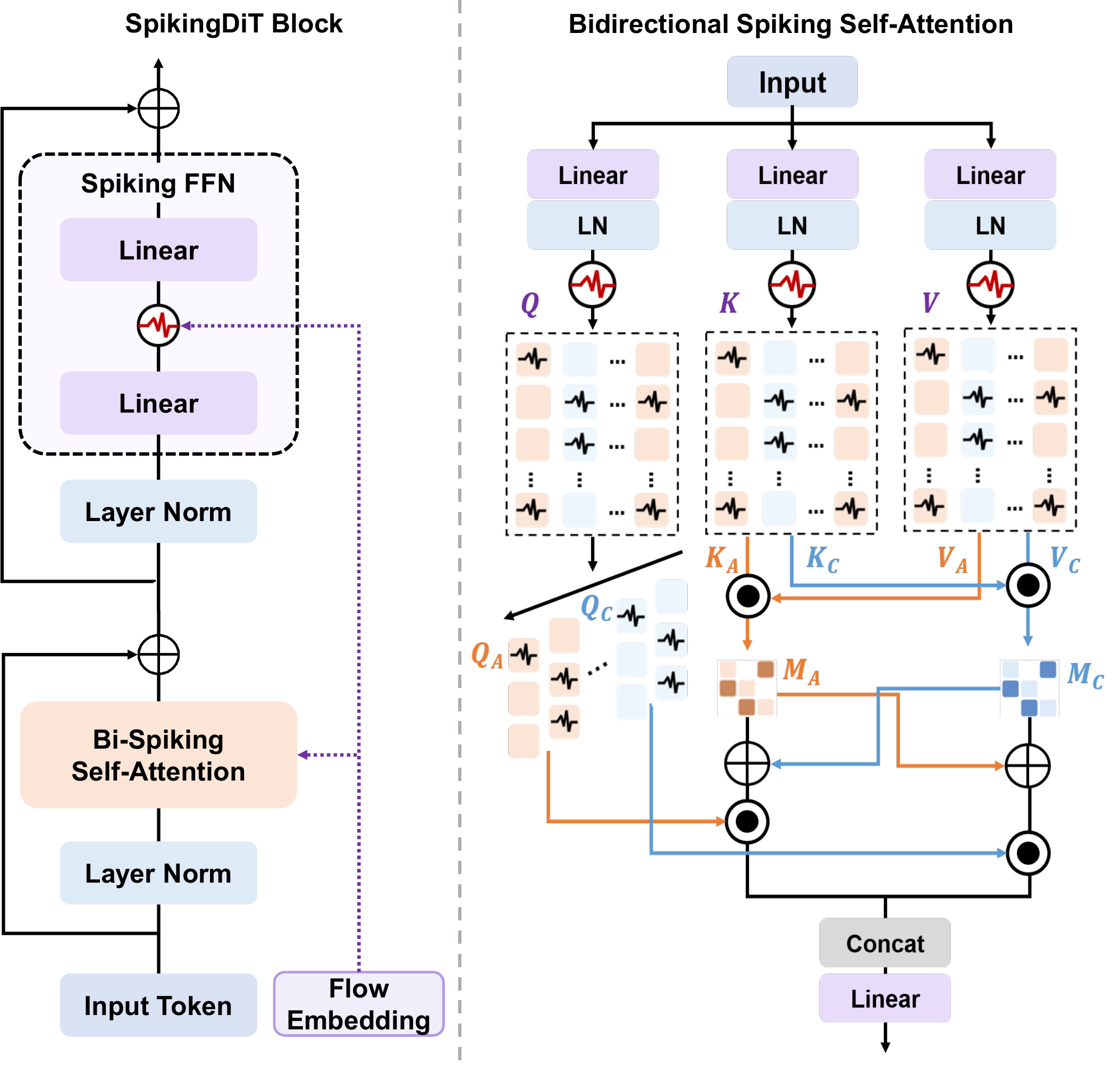}  
    \vspace{-5mm}
    \caption{Left: architecture of spiking diffusion transformer block. Right: bidirectional spiking self-attention.}
    \label{fig:spiking dit and attention}
    \vspace{-5mm}
\end{figure}

\subsection{Spiking Diffusion Transformer}

We construct SpikingDiT by integrating flow-parametric spiking neurons and bidirectional spiking self-attention into a unified backbone. The backbone learns a flow-matching velocity field for action generation and supports future visual prediction through the updated context, enabling joint modeling of continuous actions and visual latent representations. The joint input is defined as
\begin{equation}
\mathbf X^0_{t,s}
=
[\Phi_a(\mathbf A_{t,s});\mathbf C_t]
\in\mathbb R^{(N_A+N_C)\times d},
\end{equation}
where \(N_A\) and \(N_C\) denote the numbers of action and context tokens, respectively, and \(d\) is the backbone dimension.

SpikingDiT consists of \(L\) blocks and executes \(T\) spiking time-steps per velocity-field evaluation. For \(k=1,\ldots,T\), we set \(\mathbf X^{0,k}_{t,s}=\mathbf X^0_{t,s}\). For brevity, we omit the fixed indices \(t,s\) in the following block equations. At time-step \(k\), the \(\ell\)-th block computes
\begin{equation}
\begin{aligned}
\widetilde{\mathbf X}^{\ell,k}
&=
\mathbf X^{\ell-1,k}
+\mathcal A_s^\ell(\mathbf X^{\ell-1,k}),\\
\mathbf X^{\ell,k}
&=
\widetilde{\mathbf X}^{\ell,k}
+\mathcal F_s^\ell(\widetilde{\mathbf X}^{\ell,k}),
\end{aligned}
\end{equation}
where \(\mathcal A_s^\ell\) and \(\mathcal F_s^\ell\) denote the BSSA and spiking FFN branches, respectively. Each branch applies LayerNorm and channel-wise gating conditioned on \(\mathbf e_s\) afterward. These gates are broadcast along the token dimension to modulate the contributions of the two branches; \(\odot\) denotes element-wise multiplication. The gating vectors and the flow-dependent parameters of FP-LIF remain fixed throughout each velocity-field evaluation, while membrane states evolve across the time-steps.

The BSSA branch first aggregates information from action and context tokens according to \cref{sec: bidirectional spiking self-attention}. The responses of both groups are then restored to their original token positions and merged across heads, yielding the aggregated response \(\mathbf Z^{\ell,k}\). LayerNorm, FP-LIF, and an output projection subsequently produce
\begin{equation}
\begin{aligned}
\mathbf S_{\mathrm{attn}}^{\ell,k}=
\mathcal{SN}_{\mathrm{FP}}^\ell
\!\left(
\operatorname{LN}(\mathbf Z^{\ell,k})
\right),\
\mathbf B^{\ell,k}=\mathbf S_{\mathrm{attn}}^{\ell,k}\mathbf W_O^\ell,
\end{aligned}
\end{equation}
where \(\mathcal{SN}_{\mathrm{FP}}^\ell\) denotes FP-LIF, \(\mathbf W_O^\ell\) is the output projection, and \(\mathbf B^{\ell,k}\) is the output of \(\operatorname{BSSA}_s^\ell\) before channel-wise gating. FP-LIF converts the normalized aggregated response into binary spikes, which the output projection maps to continuous-valued features for residual updates.

The spiking FFN branch further transforms the channel representations. Given the normalized input \(\mathbf U\), it first projects features into an expanded hidden space, generates spikes through normalization and FP-LIF, and then projects them back to the backbone dimension:
\begin{equation}
\mathbf S_{\mathrm{ffn}}^{\ell,k}=
\mathcal{SN}_{\mathrm{FP}}^\ell
(\operatorname{LN}(\mathbf U\mathbf W_1^\ell)), \ \operatorname{SFN}_s^\ell(\mathbf U)=
\mathbf S_{\mathrm{ffn}}^{\ell,k}\mathbf W_2^\ell,
\end{equation}
where \(\mathbf W_1^\ell\in\mathbb R^{d\times d_{\mathrm{ff}}}\) and \(\mathbf W_2^\ell\in\mathbb R^{d_{\mathrm{ff}}\times d}\) expand and reduce the feature dimension, respectively.

After all the blocks, the model aggregates the final-layer continuous residual states across internal time-steps and applies normalization to obtain the backbone readout:
\begin{equation}
\begin{aligned}
& \mathbf H_{t,s}=
\operatorname{LN}\!\left(
\mathcal R_T\!\left(
\mathbf X^{L,1}_{t,s},\ldots,\mathbf X^{L,T}_{t,s}
\right)
\right),\\
& [\mathbf H^A_{t,s};\mathbf H^C_{t,s}]=
\mathbf H_{t,s},
\end{aligned}
\end{equation}
where \(\mathcal R_T\) denotes temporal aggregation of continuous states. The readout is partitioned into action representations \(\mathbf H^A_{t,s}\) and context representations \(\mathbf H^C_{t,s}\). The former are mapped by \(h_a\) to the action velocity field, while the latter are accessed by decoder \(D_f\) using independent learnable future queries \(\mathbf Q_f\) to predict future visual latents. The future prediction loss backpropagates through the shared context representations into the backbone, enabling joint learning of action generation and future visual prediction.

\begin{table*}[t]
    \centering
    \caption{Comparison on LIBERO \cite{liu2023libero} benchmark. We report suite-level
    and overall average success rates on 50 rollouts per task.}
    \vspace{-3mm}
    \label{tab:libero_comparison}
    \small
    \setlength{\tabcolsep}{8pt}
    \renewcommand{\arraystretch}{1}
    \resizebox{\textwidth}{!}{%
    \begin{tabular}{lcccccccc}
        \toprule
        \multirow{2}{*}{\textbf{Method}}
        & \multicolumn{3}{c}{\textbf{Computational Efficiency}}
        & \multicolumn{5}{c}{\textbf{LIBERO Success Rate (\%)}} \\
        \cmidrule(lr){2-4}
        \cmidrule(lr){5-9}
        & \textbf{Params (B)}\(\downarrow\)
        & \textbf{OPs (G)}\(\downarrow\)
        & \textbf{Energy (mJ)}\(\downarrow\)
        & \textbf{Spatial}
        & \textbf{Object}
        & \textbf{Goal}
        & \textbf{Long}
        & \textbf{Avg.\(\uparrow\)} \\
        \midrule

        \multicolumn{9}{c}{\textit{ANN-based Methods}} \\
        \midrule
        \addlinespace[2pt]

        OpenVLA \cite{kim2024openvla}
        & 7.5 & 4158.3 & 9564
        & 84.7 & 88.4 & 79.2 & 53.7 & 76.5 \\
        
        \(\pi_0\) (PaliGemma-3B) \cite{shukor2025smolvla}
        & 3.0 & 4371.9 & 10055
        & 96.8 & 98.8 & 95.8 & 85.2 & 94.2 \\
        
        \(\pi_0\) (3.3B) \cite{black2024pi_0}
        & 3.3 & 4527.6 & 11279
        & 90.0 & 86.0 & 95.0 & 73.0 & 86.0 \\
        
        \(\pi_{0.5}\) \cite{intelligence2025pi_}
        & 3.4 & 5014.2 & 11533
        & 98.0 & 98.2 & 98.0 & 92.4 & 96.9 \\
        
        CogVLA \cite{li2026cogvla}
        & 8.3 & 3299.2 & 7588
        & 98.6 & 98.8 & 96.6 & 95.4 & 97.4 \\
        
        SmolVLA \cite{shukor2025smolvla}
        & 2.3 & 521.1 & 1199
        & 93.0 & 94.0 & 91.0 & 77.0 & 88.8 \\
        
        DreamVLA \cite{zhang2026dreamvla}
        & 0.7 & 995.2 & 2289
        & 97.5 & 94.0 & 89.5 & 89.5 & 92.6 \\
        
        \midrule
        \multicolumn{9}{c}{\textit{SNN-based Methods}} \\
        \midrule
        \addlinespace[2pt]
        
        Spike-driven VLA \cite{wang2026spike}
        & 0.15 & 15.68 & 20.9
        & 95.0 & 95.4 & 96.6 & 82.4 & 92.4 \\
        
        \rowcolor{spikewamblue}
        \textbf{SpikeWAM (Ours)}
        & \textbf{\(0.32^{*}\)} & 15.75 & 21.4
        & \textbf{97.5} & \textbf{96.4}
        & \textbf{96.8} & \textbf{85.7} & \textbf{94.1} \\

        \bottomrule
    \end{tabular}%
    }
    \par\vspace{2pt}
    \noindent\parbox{\textwidth}{%
        \raggedright\footnotesize
        \textsuperscript{*} 0.32B denotes the total number of parameters,
        of which 0.2B are trainable.
    }
\vspace{-5mm}
\end{table*}

\begin{figure*}[t]
    \centering  
    \includegraphics[width=\linewidth]{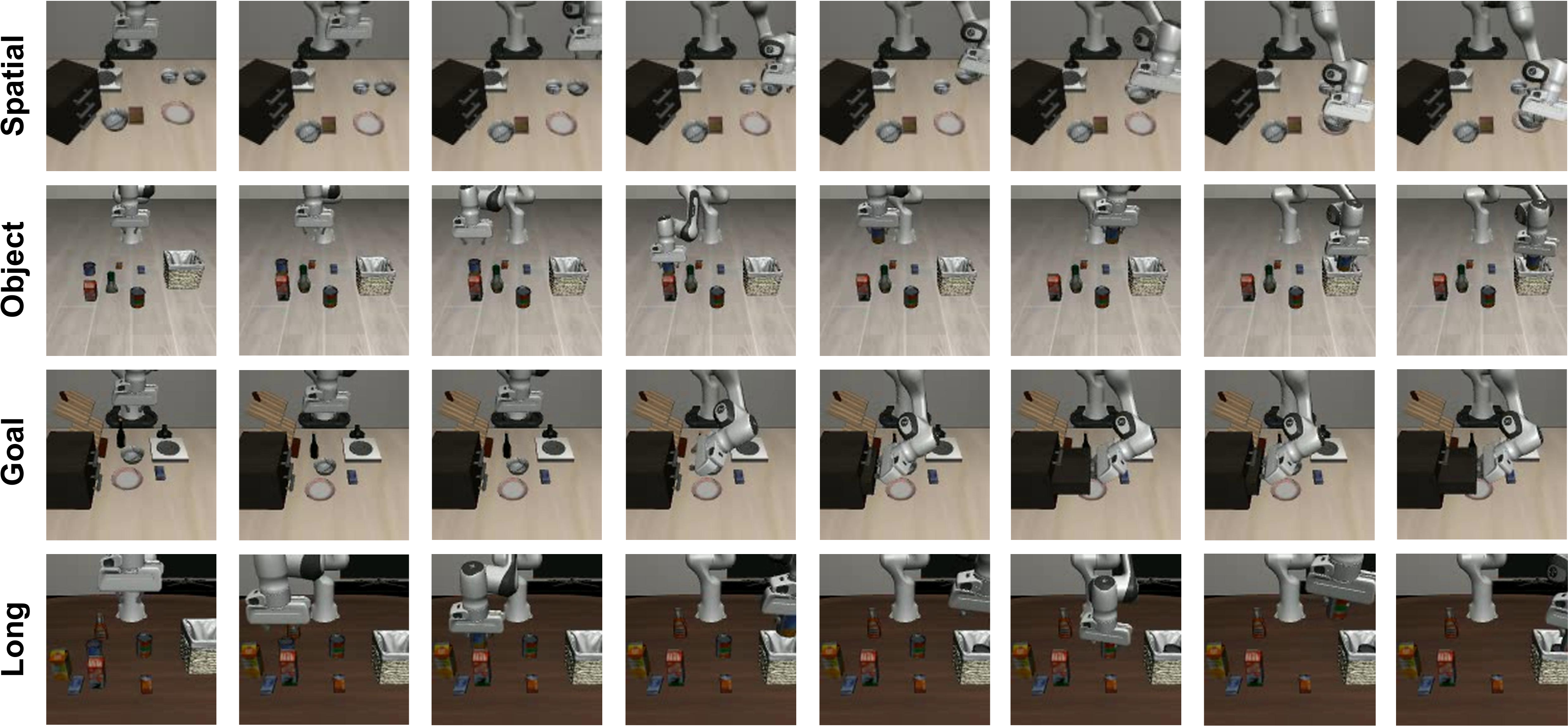}  
    \vspace{-6mm}
    \caption{Qualitative results of SpikeWAM on LIBERO \cite{liu2023libero} benchmark.}
    \label{fig:libero}
    \vspace{-5mm}
\end{figure*}

\section{Experiments}

\subsection{Experiment Setup}

\textbf{Benchmark.} We evaluate SpikeWAM on three complementary benchmarks: LIBERO \cite{liu2023libero}, RoboTwin2.0 \cite{chen2025robotwin}, and Meta-World \cite{yu2020meta}. For LIBERO, we consider four suites: Spatial, Object, Goal, and Long, each containing 10 language-conditioned tasks that examine spatial relationships, object variations, goal variations, and long-horizon manipulation, respectively. RoboTwin2.0 provides 50 dual-arm manipulation tasks and supports evaluation under clean and domain-randomized conditions, allowing us to assess bimanual coordination and robustness to environmental variations. Meta-World contains 50 diverse tabletop manipulation tasks, providing a broad evaluation of continuous control across different manipulation skills. These benchmarks assess SpikeWAM across single and dual-arm manipulation, long-horizon tasks, and varied visual and physical interactions.

\textbf{Humanoid Robot Simulation.} To assess SpikeWAM for humanoid control, we build a Unitree G1 simulation environment in mjlab \cite{zakka2026mjlablightweightframeworkgpuaccelerated} using a 29-joint floating-base model. GPU-parallel physics simulation runs on MuJoCo-Warp, a backend built on NVIDIA Warp. We consider four tasks: raising a hand to a target position (raise), walking, jogging, and simple dancing. For each task, we convert reference motions into sequences of joint configurations, body positions, and velocities. We then train motion-tracking experts using proximal policy optimization (PPO) \cite{schulman2017proximal} to follow these references while maintaining balance. Expert rollouts provide state histories, reference motion segments, and action labels for training SpikeWAM to predict conditional action sequences. During closed-loop execution, SpikeWAM generates an eight-step action chunk at each inference. We evaluate task completion, motion-tracking accuracy, and closed-loop stability across all four tasks.

\subsection{Main Results}

\textbf{Results on LIBERO.} As shown in the \cref{tab:libero_comparison} and \cref{fig:libero}, SpikeWAM achieves an average success rate of 94.1\% on LIBERO. Its success rates on Spatial, Object, Goal, and Long are 97.5\%, 96.4\%, 96.8\%, and 85.7\%, respectively. It outperforms OpenVLA \cite{kim2024openvla}, SmolVLA \cite{shukor2025smolvla}, and DreamVLA \cite{zhang2026dreamvla} by 17.6, 5.3, and 1.5 percentage points, respectively. It also closely matches \(\pi_0\) \cite{shukor2025smolvla} while substantially reducing computational cost. Compared with Spike-driven VLA \cite{wang2026spike}, SpikeWAM achieves higher success rates across all four suites. Gains reach 2.5 percentage points on Spatial and 3.3 on Long, highlighting its strengths in spatial and long-horizon manipulation. Despite its larger parameter count, SpikeWAM incurs only small increases in operation count and estimated energy consumption. 

\begin{figure}[htbp]
    \centering  
    \includegraphics[width=\linewidth]{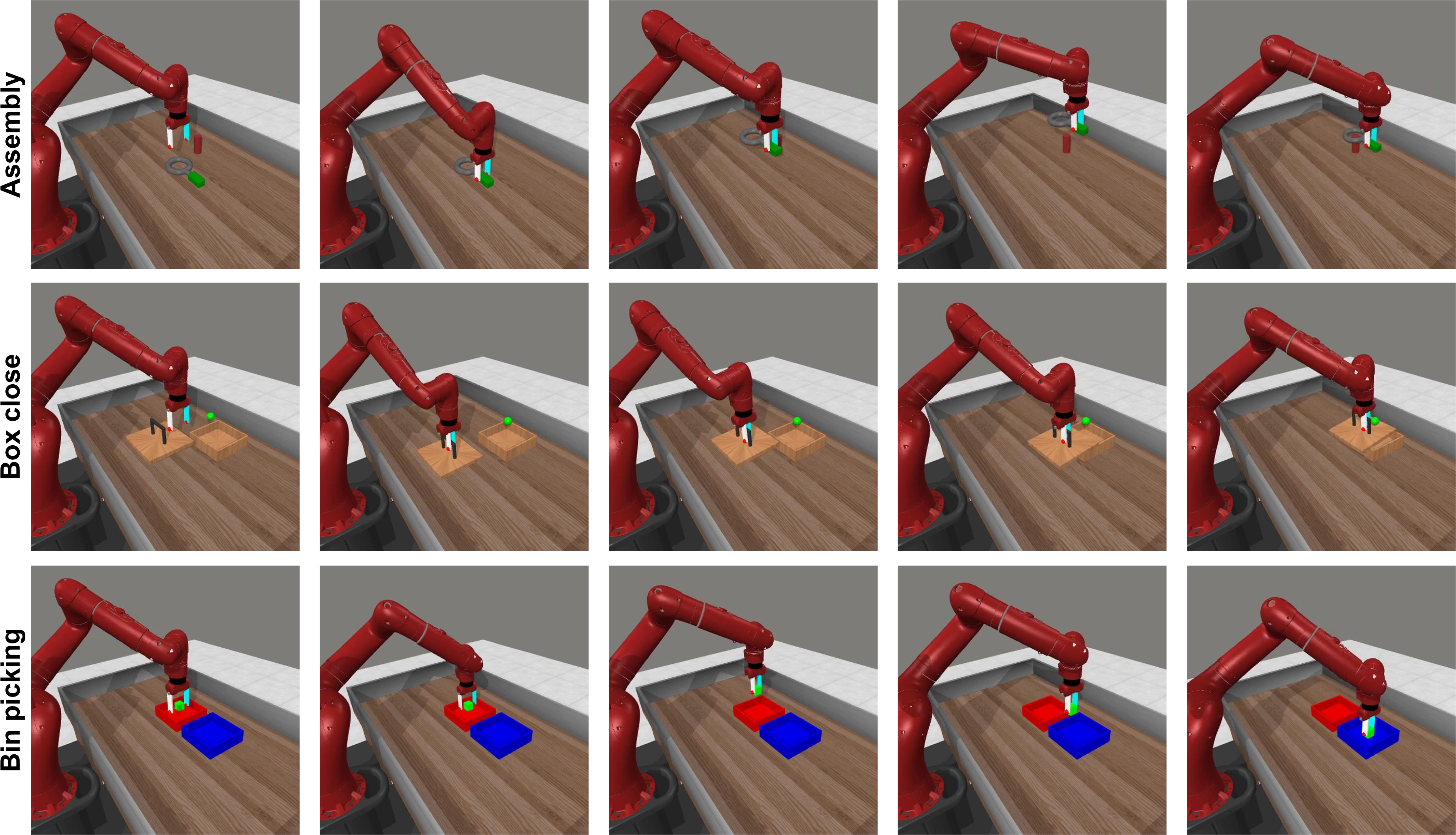}  
    \vspace{-6mm}
    \caption{Qualitative results on Meta-World \cite{yu2020meta} benchmark.}
    \label{fig:meta world visualization}
    \vspace{-4mm}
\end{figure}

\textbf{Results on RoboTwin2.0.} As shown in the \cref{tab:robotwin_comparison} and \cref{fig:qualitative visualization of robotwin}, SpikeWAM achieves success rates of 79.68\% and 78.94\% under the Clean and Random settings of RoboTwin 2.0, respectively. Its average success rate of 79.31\% exceeds those of \(\pi_0\) \cite{black2024pi_0} and X-VLA \cite{zheng2026x} by 17.15 and 6.45 percentage points, respectively. SpikeWAM trails \(\pi_{0.5}\) \cite{intelligence2025pi_} by only 0.44 percentage points on average but outperforms it by 2.18 percentage points under the Random setting. From Clean to Random, its success rate drops by only 0.74 percentage points, compared with 5.98 for \(\pi_{0.5}\) \cite{intelligence2025pi_}, indicating stable performance under environmental randomization. SpikeWAM combines competitive performance with a smaller model and lower estimated computational energy. Compared with ABot-M0 \cite{yang2026abot}, it uses only \(1/8\) of the total parameters, while its average success rate is just 1.49 percentage points lower. These results highlight the favorable trade-off between performance and efficiency offered by SpikeWAM for bimanual manipulation.

\textbf{Results on Meta-World.} As shown in \cref{tab:metaworld_comparison}, SpikeWAM achieves the highest average success rate of 82.8\% among the compared methods. It exceeds Evo-1 \cite{lin2026evo} and SmolVLA (2.25B) \cite{shukor2025smolvla} by 2.2 and 14.6 percentage points, respectively. SpikeWAM also leads on the Easy and Medium groups, reaching 93.7\% and 80.6\%, respectively. Representative manipulation trajectories from the Meta-World benchmark are shown in \cref{fig:meta world visualization}. SpikeWAM has 0.32B parameters, only 41.6\% of the reported parameter count of Evo-1. Its computational cost and estimated energy consumption are 11.3G operations and 12.5 mJ, respectively. These represent reductions of approximately 99.7\% and 99.9\% relative to Evo-1, illustrating the theoretical efficiency of its compact spiking architecture. Compared with Spike-driven VLA \cite{wang2026spike}, SpikeWAM improves the average success rate by 10.4 percentage points. It gains 19.6 percentage points on Very Hard tasks while trailing by just 0.4 points on Hard. Despite its larger parameter count, SpikeWAM increases computation by only 0.8G operations and estimated energy consumption by 0.9 mJ. These results show that SpikeWAM achieves higher task success with inference costs close to the existing spiking baseline, offering a competitive performance--efficiency trade-off.

\begin{figure}[t]
    \centering  
    \includegraphics[width=\linewidth]{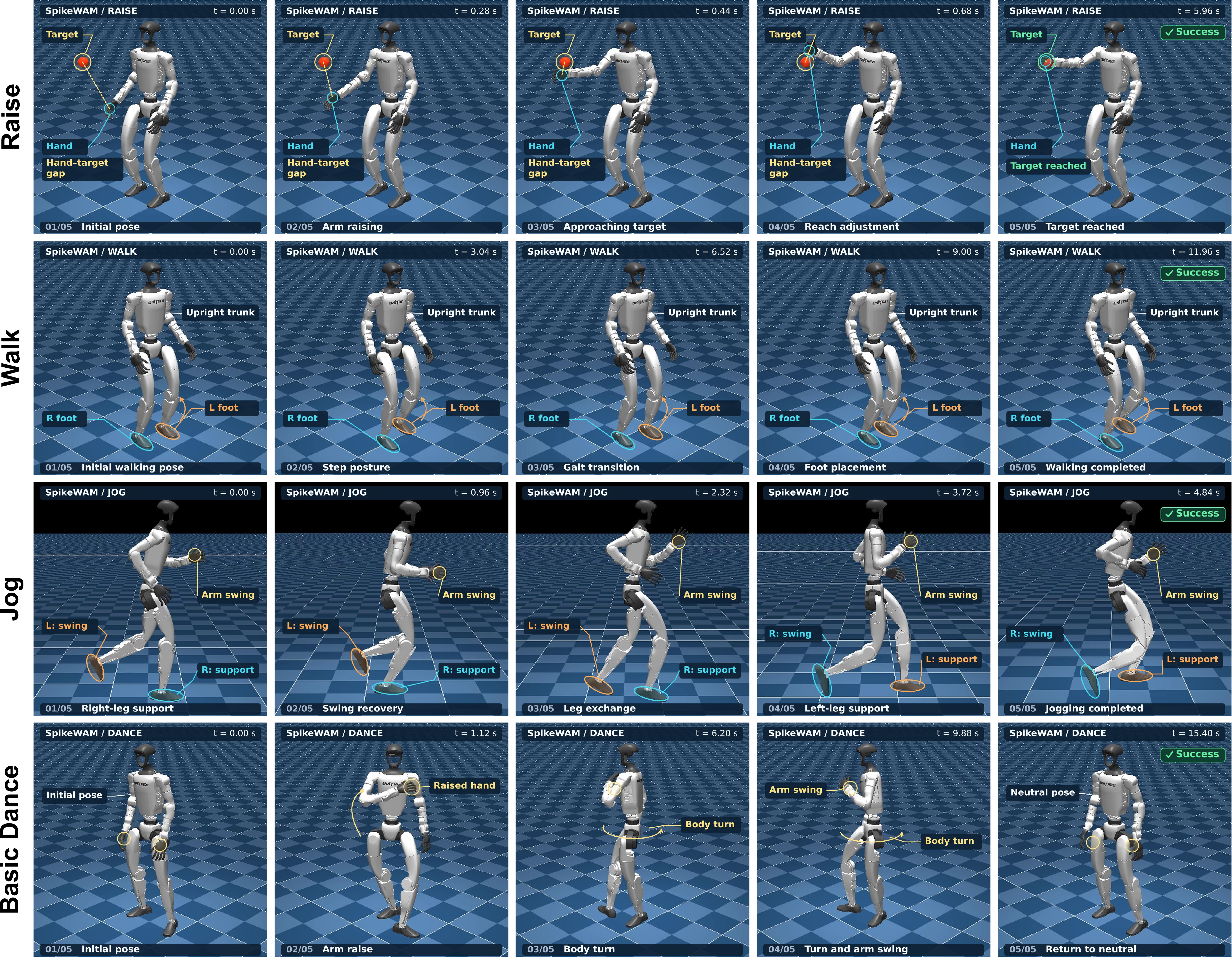}  
    \vspace{-6mm}
    \caption{Qualitative visualization of humanoid task execution with SpikeWAM in simulation.}
    \label{fig:humanoid simulation}
    \vspace{-7mm}
\end{figure}

\begin{table*}[t]
    \centering
    \caption{Comparison on the Meta-World \cite{yu2020meta} benchmark. Our method is evaluated over 50 episodes per task.}
    \vspace{-3mm}
    \label{tab:metaworld_comparison}
    \small
    \setlength{\tabcolsep}{8pt}
    \renewcommand{\arraystretch}{1}

    \resizebox{\linewidth}{!}{%
    \begin{tabular}{lcccccccc}
        \toprule
        \multirow{2}{*}{\textbf{Method}}
        & \multicolumn{3}{c}{\textbf{Computational Efficiency}}
        & \multicolumn{5}{c}{\textbf{Meta-World Success Rate (\%)}} \\
        \cmidrule(lr){2-4}
        \cmidrule(lr){5-9}
        & \textbf{Params (B)\(\downarrow\)}
        & \textbf{OPs (G)\(\downarrow\)}
        & \textbf{Energy (mJ)\(\downarrow\)}
        & \textbf{Easy}
        & \textbf{Medium}
        & \textbf{Hard}
        & \textbf{V.Hard}
        & \textbf{Avg.\(\uparrow\)} \\
        \midrule

        \multicolumn{9}{c}{\textit{ANN-based Methods}} \\
        \midrule
        \addlinespace[2pt]

        TinyVLA \cite{wen2025tinyvla}
        & 0.42 & 1259.1 & 2896.0
        & 77.6 & 21.5 & 11.4 & 15.8 & 31.6 \\

        \(\pi_0\) \cite{black2024pi_0}
        & 3.2 & 3069.8 & 7060.6
        & 71.8 & 48.2 & 41.7 & 30.0 & 47.9 \\


        SmolVLA (2.25B) \cite{shukor2025smolvla}
        & 2.25 & 4239.5 & 9751.1
        & 87.1 & 51.8 & 70.0 & 64.0 & 68.2 \\

        Evo-1 \cite{lin2026evo}
        & 0.77 & 4330.2 & 9960.0
        & 89.2 & 76.8 & 77.2 & 79.2 & 80.6 \\

        \addlinespace[2pt]
        \midrule
        \multicolumn{9}{c}{\textit{SNN-based Methods}} \\
        \midrule
        \addlinespace[2pt]

        Spike-driven VLA \cite{wang2026spike}
        & 0.15 & 10.5 & 11.6
        & 85.1 & 66.7 & 81.7 & 56.0 & 72.4 \\

        \rowcolor{spikewamblue}
        \textbf{SpikeWAM (Ours)}
        & \textbf{\(0.32^{*}\)} & 11.3 & 12.5
        & \textbf{93.7} & \textbf{80.6} & \textbf{81.3} & \textbf{75.6}& \textbf{82.8} \\

        \bottomrule
    \end{tabular}%
    }
    \par\vspace{2pt}
    \noindent\parbox{\textwidth}{%
        \raggedright\footnotesize
        \textsuperscript{*} 0.32B denotes the total number of parameters,
        of which 0.2B are trainable.
    }
\vspace{-5mm}
\end{table*}

\begin{table*}[t]
    \centering
    \caption{Comparison on the RoboTwin2.0 \cite{chen2025robotwin} benchmark (50 tasks). Each task is evaluated over 50 rollouts.}
    \vspace{-3mm}
    \label{tab:robotwin_comparison}
    \small
    \setlength{\tabcolsep}{8pt}
    \renewcommand{\arraystretch}{1}
     \resizebox{0.9\linewidth}{!}{%
    \begin{tabular}{lcccccc}
        \toprule
        \multirow{2}{*}{\textbf{Method}}
        & \multicolumn{3}{c}{\textbf{Computational Efficiency}}
        & \multicolumn{3}{c}{\textbf{RoboTwin 2.0 Success Rate (\%)}} \\
        \cmidrule(lr){2-4}
        \cmidrule(lr){5-7}
        & \textbf{Params (B)\(\downarrow\)}
        & \textbf{OPs (G)\(\downarrow\)}
        & \textbf{Energy (mJ)\(\downarrow\)}
        & \textbf{Clean}
        & \textbf{Random}
        & \textbf{Average\(\uparrow\)} \\
        \midrule
        \(\pi_{0}\) \cite{black2024pi_0}
        & 3.0 & 6960.5 & 32016 & 65.92 & 58.40 & 62.16 \\
        \(\pi_{0.5}\) \cite{intelligence2025pi_}
        & 3.4 & 7370.2 & 33902 & 82.74 & 76.76 & 79.75 \\
        X-VLA \cite{zheng2026x}
        & 0.9 & 922.5 & 4241 & 72.88 & 72.84 & 72.86 \\
        ABot-M0 \cite{yang2026abot}
        & 4.0 & 4097.1 & 18842 & 81.20 & 80.40 & 80.80 \\
        \rowcolor{spikewamblue}
        \textbf{SpikeWAM (Ours)}
        & \textbf{\(0.32^{*}\)} & 20.53 & 23.47
        & \textbf{79.68} & \textbf{78.94} & \textbf{79.31} \\
        \bottomrule
    \end{tabular}%
    }
    \par\vspace{2pt}
    \noindent\makebox[\linewidth][c]{%
        \parbox{0.9\linewidth}{%
            \raggedright\footnotesize
            \textsuperscript{*} 0.32B denotes the total number of parameters,
            of which 0.2B are trainable.
        }%
    }
\vspace{-8mm}
\end{table*}

\textbf{Humanoid Robot Simulation.} The qualitative results (\cref{fig:humanoid simulation}) show SpikeWAM’s control capabilities across four humanoid tasks. In raise, the robot lifts its arm and adjusts its hand position to reach the target. In walk, it completes step transitions and foot placement while keeping its torso upright. In jog, it alternates between left- and right-leg support with coordinated arm swings. In dance, it raises its arm, turns its body, and swings its arms before returning to a neutral pose. These trajectories demonstrate goal-directed arm movements and coordinated whole-body motion, providing initial evidence that SpikeWAM can extend from robotic manipulation to closed-loop humanoid control.

\subsection{Ablation Study}

\begin{figure}[t]
    \centering  
    \includegraphics[width=0.9\linewidth]{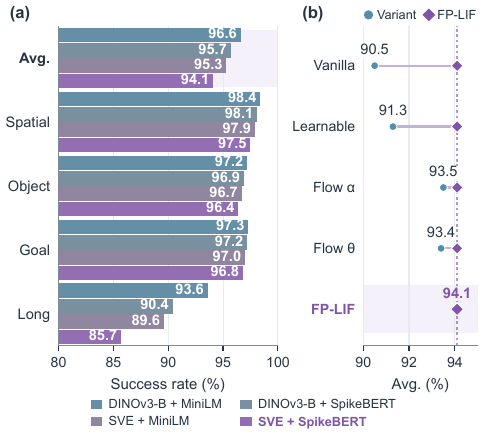}  
    \vspace{-3mm}
    \caption{Ablation study (refer to \cref{supp: ablation settings}): (a) effect of multimodal encoder; (b) effect of flow-parametric neuron dynamics.}
    \label{fig:ablation of encoder and neuron}
    \vspace{-8mm}
\end{figure}

\textbf{Effect of Multimodal Encoder.} We compare four combinations of two vision encoders, DINOv3-B \cite{simeoni2025dinov3} and SVE (refer to \cref{supp: model details}), and two language encoders, MiniLM \cite{wang2020minilm,reimers2019sentence,all-minilm-l6-v2} and SpikeBERT (refer to \cref{supp: model details}). As shown in \cref{fig:ablation of encoder and neuron}, DINOv3-B + MiniLM achieves the highest average success rate of 96.6\%. Replacing the language or vision encoder yields 95.7\% for DINOv3-B + SpikeBERT and 95.3\% for SVE + MiniLM, respectively. Our main experiments use SVE + SpikeBERT, which achieves 94.1\%, trailing the ANN encoder pair by 2.5\%. With MiniLM fixed, replacing the vision encoder reduces average success by 1.3\%. With SVE fixed, replacing the language encoder causes a further drop of 1.2\%. The spiking encoder pair retains success rates of 97.5\%, 96.4\%, and 96.8\% on Spatial, Object, and Goal, respectively. On Long, it achieves 85.7\%, falling 7.9\% below the ANN encoder pair. These results demonstrate that SpikeWAM supports spiking vision and language encoders, with the remaining performance gap concentrated in long-horizon tasks.

\textbf{Effect of Flow-Parametric Neuron Dynamics.} We compare FP-LIF with vanilla LIF, statically learnable LIF, and variants that condition only membrane retention or firing thresholds on flow-time (\cref{fig:ablation of encoder and neuron}). Vanilla and learnable LIF achieve average success rates of 90.5\% and 91.3\% on LIBERO, respectively. FP-LIF reaches 94.1\%, improving on them by 3.6\% and 2.8\%. These results support conditioning neuron dynamics on flow-time to improve control performance. Conditioning only membrane retention or firing thresholds yields 93.5\% and 93.4\%, respectively. These variants exceed statically learnable LIF by 2.2\% and 2.1\%. The full FP-LIF further improves these results by 0.6\% and 0.7\%. This supports jointly conditioning membrane retention and firing thresholds during action generation.

\begin{figure}[t]
    \centering  
    \includegraphics[width=\linewidth]{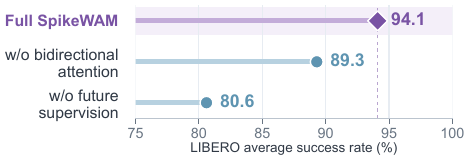}  
    \vspace{-8mm}
    \caption{Ablations of bidirectional spiking attention and future supervision on LIBERO \cite{liu2023libero} benchmark (refer to \cref{supp: ablation settings}).}
    \label{fig:ablation attention future}
    \vspace{-6mm}
\end{figure}

    









\textbf{Effects of Bidirectional Attention and Future Supervision.} As shown in \cref{fig:ablation attention future}, disabling action-to-context information flow while retaining future supervision reduces the average success rate on LIBERO from 94.1\% to 89.3\%, a drop of 4.8\%. This suggests that allowing context representations to incorporate current action information improves control performance. With bidirectional attention retained, removing future supervision lowers the average success rate to 80.6\%, a drop of 13.5\%. This indicates that future visual prediction provides useful auxiliary supervision for learning the action policy. These ablations support the individual contributions of bidirectional interaction and future supervision to SpikeWAM’s performance.

\begin{figure}[htbp]
    \centering
    \vspace{-2mm}
    \includegraphics[width=\linewidth]{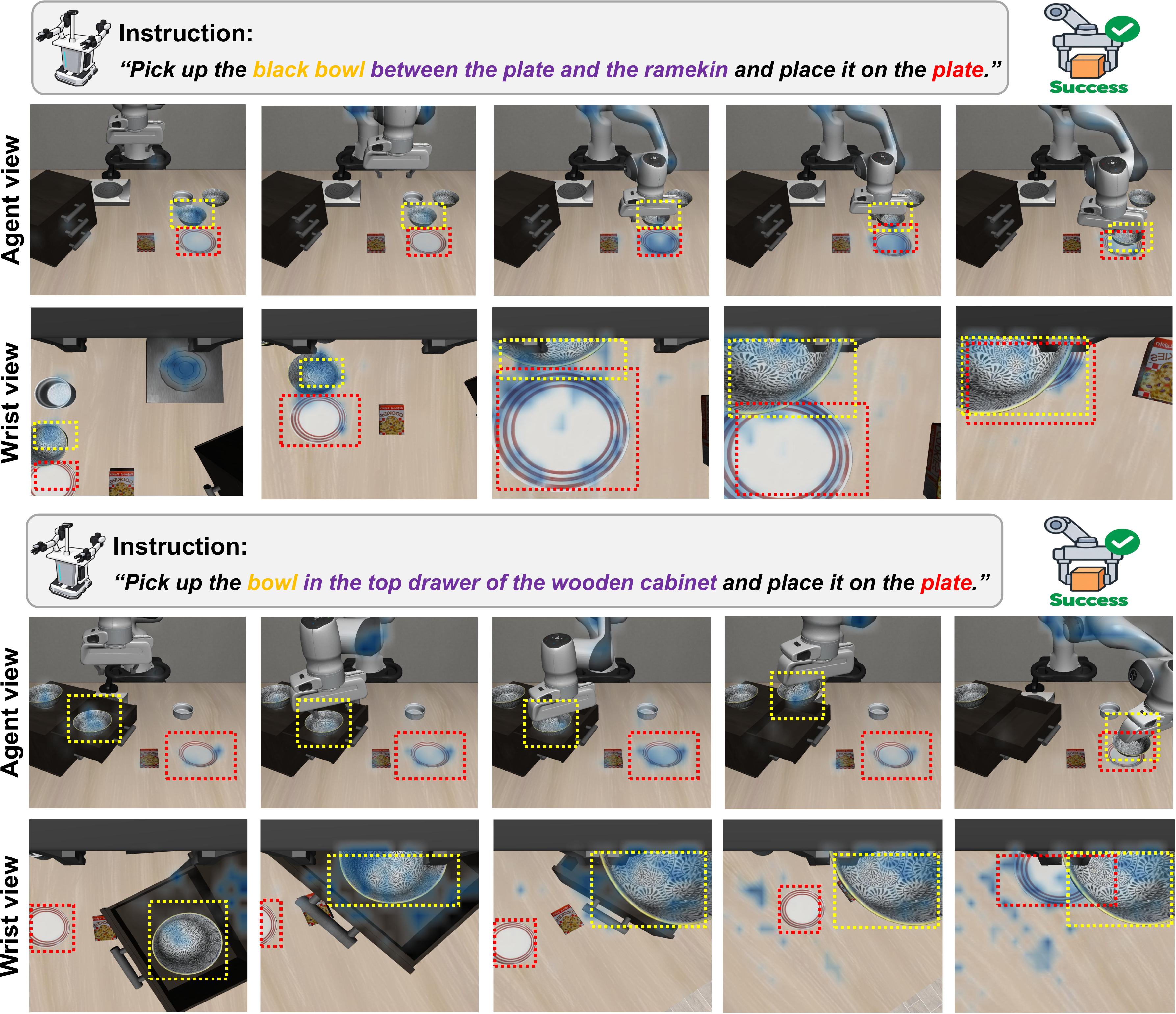}  
    \vspace{-6mm}
    \caption{Qualitative visualization of SpikeWAM’s projected action-to-visual attention on LIBERO \cite{liu2023libero} benchmark.}
    \label{fig:projection}
    \vspace{-4mm}
\end{figure}

\subsection{Qualitative Analysis}

\textbf{Qualitative Analysis of Task Execution and Visual Responses.} As shown in the \cref{fig:projection}, we analyze SpikeWAM’s spatial responses using execution sequences from two camera views and visual response heatmaps. Yellow and red dashed boxes mark the target bowl and destination plate, respectively. In the tabletop task, some strong responses overlap with the bowl, plate, and nearby regions. Responses in the wrist view change with local observations as the arm approaches, grasps, and transports the object. In the drawer task, the \cref{fig:projection} also show local responses around the bowl, drawer boundaries, and placement region. Together with the two successful rollouts, these visualizations suggest that SpikeWAM retains information about objects and local structures throughout manipulation. They provide qualitative insight into the relationship between visual representations and action execution.

\begin{figure}[t]
    \centering  
    \includegraphics[width=\linewidth]{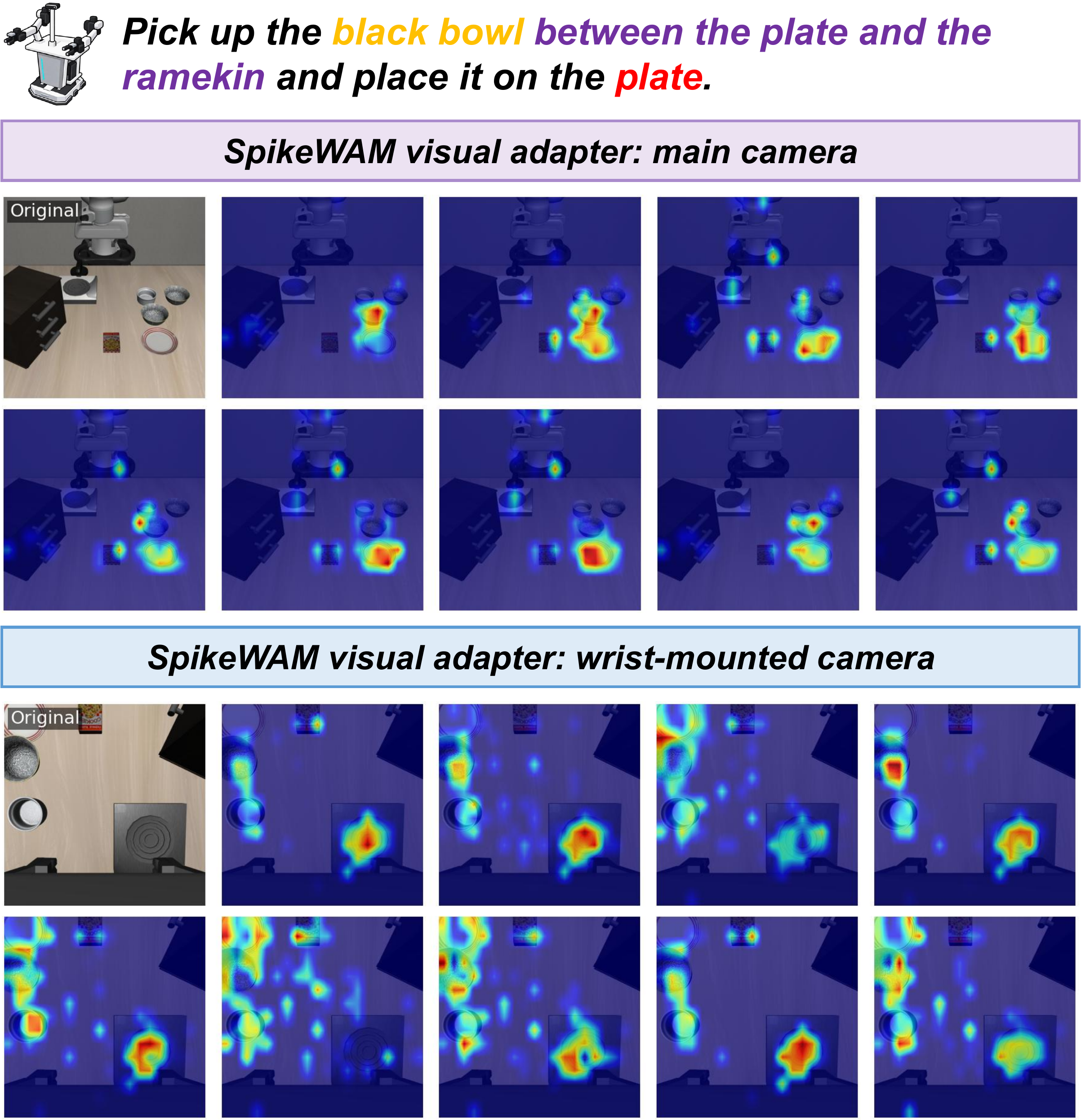}  
    \vspace{-6mm}
    \caption{Spatial response heatmaps of Spiking Visual Adapter.}
    \label{fig:visual adapter}
    \vspace{-7mm}
\end{figure}

\textbf{Qualitative Analysis of Spiking Visual Adapter.} We visualize the responses of the Spiking Visual Adapter (\cref{supp: spiking visual adapter}) to examine the spatial distribution of visual representations (\cref{fig:visual adapter}). In the main camera view, several maps show strong activations around the bowl, plate, and nearby regions. In the wrist view, responses cover nearby objects, local boundaries, and parts of the scene structure. Activation locations and spatial coverage vary across maps, indicating selective responses to different regions. These observations suggest that spiking visual adaptation preserves information about objects and local structures, providing spatially informative features for the shared backbone.

\section{Conclusion}

We presented SpikeWAM, a spiking world-action model that jointly generates continuous actions and predicts future visual latents through a shared backbone. Its SpikingDiT integrates flow-parametric neuronal dynamics, bidirectional spiking attention, and continuous readouts to support joint modeling. Experiments on LIBERO, RoboTwin 2.0, and Meta-World demonstrate competitive control performance with low computational cost and theoretical energy consumption. Ablations support the contributions of FP-LIF, bidirectional interaction, and future supervision. Additional humanoid simulations illustrate its potential beyond manipulation. Future work will explore longer-horizon latent prediction to anticipate delayed action outcomes and improve planning in complex, multi-stage tasks.

\section*{LLM Usage Statement}

During manuscript preparation, we used large language models (GPT-6.1 sol) to assist with language editing, including correcting grammar, improving clarity and flow, and refining academic phrasing. All suggested changes were reviewed by the authors and revised where necessary to preserve the intended meaning and technical accuracy. The authors take full responsibility for the accuracy, originality, and integrity of the final manuscript.

{
    \small
    \bibliographystyle{ieeenat_fullname}
    \bibliography{main}
}

\clearpage
\renewcommand{\thesection}{\Alph{section}}
\setcounter{section}{0}
\setcounter{page}{1}
\maketitlesupplementary

\section{Background on Latent World Action Model}

Latent world action models link environment prediction and action generation by modeling future visual representations. These methods aim to capture control-relevant changes in compact representations and reduce the cost of high-dimensional video generation \cite{chen2026lawam,yang2026lila}. Predicted features can condition action policies \cite{chen2026lawam} or shape shared representations through auxiliary supervision \cite{yang2026lila}. Given current observations, proprioception, and task conditions, the model first constructs a context representation \(\mathbf C_t\). Explicit dynamics models predict future states from current representations and candidate actions. Joint models learn actions and future representations through a shared network. A common joint training objective can be written as
\begin{equation}
\begin{aligned}
& \mathbf Z_t^{\mathrm{future},*} = \bar E(\mathbf O_{t+\Delta}),\\
& \mathcal L_{\mathrm{joint}} = \mathcal L_{\mathrm{act}} + \lambda_{\mathrm{future}}\,D\!\left(\hat{\mathbf Z}_t^{\mathrm{future}},\mathbf Z_t^{\mathrm{future},*}\right),
\end{aligned}
\end{equation}
where \(\Delta\) is the prediction interval and \(\bar E\) is the target visual encoder. \(D\) measures the difference between predicted and target features. \(\mathcal L_{\mathrm{act}}\) denotes the action learning objective, such as a flow matching loss. Future observations provide prediction targets, while the action objective encourages representations that support control. Additional latent-space regularization can support representation learning and dynamics modeling.

Prior studies demonstrate prediction and planning in visual feature spaces. DINO-WM \cite{zhou2024dino} learns action-conditioned dynamics using spatial patch features from a pretrained DINOv2 \cite{oquab2023dinov2} encoder. It reaches visual goals by optimizing action sequences, without reconstructing images. V-JEPA 2 \cite{assran2025v} learns predictive representations through large-scale self-supervised video training. Its action-conditioned variant, V-JEPA 2-AC, supports robot planning with image goals. These studies provide a basis for linking environment prediction and robot control in visual feature spaces.

Recent work further explores how future prediction interacts with action policies. LaWAM \cite{chen2026lawam} first learns a world model driven by latent actions. It then conditions action generation on predicted future visual subgoals. LeWAM \cite{hegde2026lewam} jointly optimizes latent-state prediction, action flow matching, and latent-space regularization. It uses the learned dynamics to evaluate candidate actions. Latent prediction can therefore guide action selection during inference or constrain representations during policy training. SpikeWAM extends joint latent modeling to a shared spiking backbone. FP-LIF aligns neuronal dynamics with action-generation stages, while bidirectional spiking attention enables action--context interaction.

\begin{figure*}[t]
    \centering  
    \includegraphics[width=\linewidth]{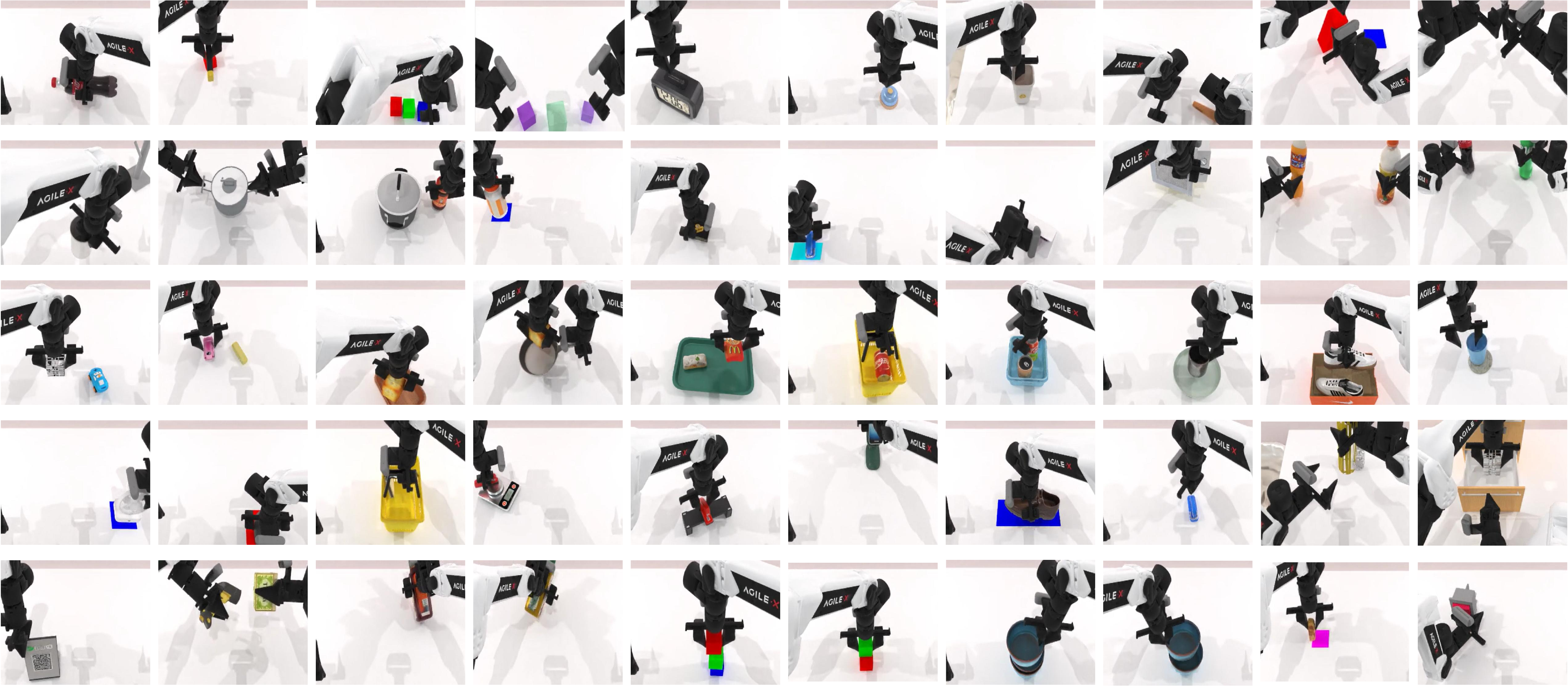}  
    \vspace{-5mm}
    \caption{Qualitative visualization of RoboTwin2.0 \cite{chen2025robotwin} benchmark (50 tasks).}
    \label{fig:qualitative visualization of robotwin}
    \vspace{-5mm}
\end{figure*}

\section{Model Details}
\label{supp: model details}

\subsection{Spiking Visual Encoder}

\textbf{Network Architecture.} Followed \cite{wang2026spike}, Spiking Visual Encoder (SVE) adopts a three-stage pyramid architecture. The first two stages contain one and two convolutional mixer blocks, respectively. These blocks extract local features through spatial and channel mixing. The third stage uses seven spiking self-attention blocks to model global spatial dependencies. Each attention block combines spike-based feature transformations with residual connections. Spike patch embedding layers progressively reduce spatial resolution and increase channel width. Given an \(H\times W\) input, the three stages produce feature maps of sizes \(C\times H/4\times W/4\), \(2C\times H/8\times W/8\), and \(4C\times H/16\times W/16\), respectively, where \(C\) is the base channel width. This hierarchy extracts fine local details at high resolution and captures global dependencies with fewer visual tokens.

\textbf{Pre-training.} We pretrain SVE on ImageNet-1K \cite{deng2009imagenet} to improve visual generalization. The dataset contains approximately 1.3 million training images and 50,000 validation images across 1,000 classes. A classification head maps visual features to 1,000 class logits. We use cross-entropy loss with a label smoothing factor of 0.1. Pretraining uses PyTorch on four NVIDIA A800 GPUs. We train for 200 epochs with \(224\times224\) inputs and a batch size of 600. The LAMB optimizer uses a base learning rate of \(6\times10^{-4}\) and weight decay of 0.05. The first 10 epochs are used for learning rate warmup. The layer-wise learning rate decay factor is 1.0, assigning the same multiplier to all backbone layers. Mixup and CutMix are disabled.

\subsection{Spiking Language Encoder} 

To ensure a fair comparison, we use the same spiking language encoder as \cite{wang2026spike}. The encoder maps a language instruction \(L\) to task-conditioned token representations for visual perception. It first tokenizes \(L\) into \(\mathcal{L}\in\mathbb{Z}^{B\times N_{\mathcal{l}}}\), where \(B\) is the batch size and \(N_{l}\) is the instruction length. A spiking BERT backbone then extracts contextual features \(\mathbf Z^{\mathrm{text}}\). These features are projected from the hidden dimension \(d_{\mathcal{l}}\) to the embedding dimension \(d\):
\begin{equation}
\begin{aligned}
\mathbf Z_{l}= E_{l}(\mathcal{L})= \operatorname{BN}\!\left(
\operatorname{Linear}_{l}
(\mathbf Z^{\mathrm{text}})
\right),
\end{aligned}
\end{equation}
where \(\mathbf Z_{l} \in\mathbb{R}^{T\times B\times N_{l}\times d}\). We initialize the backbone following \cite{wang2026spike}. It consists of 12 encoder layers, each with 12 attention heads. The hidden dimension is \(d_{l}=768\), the MLP dimension is \(3,072\), and the number of time-steps is \(T=4\). The backbone is pretrained with masked language modeling and remains frozen during SpikeWAM training.

Unlike the spiking visual encoder, which progressively reduces spatial resolution, SpikeBERT preserves the instruction token count across layers. Token, position, and segment embeddings are summed, normalized, and transformed by the shared orthogonal matrix \(\mathbf H_1\). The resulting features are processed over \(T=4\) spiking time-steps. Each encoder layer contains spiking self-attention and a spiking feed-forward network, both with residual connections.

In the attention branch, the input first passes through RMSNorm and LIF neurons. It is then transformed by \(\mathbf H_1^{\top}\) before the query, key, and value projections. The query and key branches apply RMSNorm and spiking activation to produce binary representations. The value branch additionally applies the orthogonal transform \(\mathbf H_2\) before normalization and spiking activation. Then, the spiking self-attention is computed as
\begin{align}
& \mathbf{Score}=\gamma\bigl(
(\mathbf Q\mathbf K^{\top})\odot\mathbf M
\bigr),\\
& \mathbf{Attn}=\mathcal{SN}\!\left(\mathbf{Score}\mathbf V\right),
\end{align}
where \(\mathbf M\) is the attention mask, \(\mathcal{SN}(\cdot)\) denotes the LIF spiking activation, and \(\gamma=1/\sqrt{d_h}\) is the scaling factor. With a head dimension of \(d_h=64\), we have \(\gamma=1/8\). The attention output passes through \(\mathbf H_2^{\top}\), the output projection \(\mathbf W_O\), and \(\mathbf H_1\) before residual addition.

The spiking feed-forward network mixes information across channels. Normalized features undergo spiking activation and the transform \(\mathbf H_1^{\top}\). A linear layer then expands the feature dimension from \(768\) to \(3,072\). The expanded features are transformed by the block-diagonal orthogonal matrix \(\mathbf H_3\), which contains four \(768\times768\) blocks. After a second spiking activation, the features pass through \(\mathbf H_3^{\top}\), a down-projection, and \(\mathbf H_1\) before residual addition. Finally, a linear projection followed by batch normalization maps the encoder outputs \(\mathbf Z^{\mathrm{text}}\) to the backbone dimension:
\begin{equation}
\mathbf Z_{l} =
\operatorname{BN}\!\left(
\operatorname{Linear}_{l}
\!\left(\mathbf Z^{\mathrm{text}}\right)
\right)
\in\mathbb R^{T\times B\times N_{l}\times d}.
\end{equation}
where \(B\) is the batch size, \(N_{l}\) is the instruction length, \(d_{\mathcal l}=768\) is the encoder hidden dimension, and \(d\) is the SpikeWAM backbone dimension. The projected language features provide task semantics for the shared backbone.

\subsection{Spiking Visual Adapter}
\label{supp: spiking visual adapter}

Pretrained visual encoders provide rich spatial and semantic information. However, their outputs often contain many patch tokens and differ in feature width from the shared spiking backbone. Directly using these features increases the cost of subsequent joint modeling. We therefore introduce a Spiking Visual Adapter (SVA) for feature fusion, token compression, and spiking feature adaptation. SVA aims to preserve object information and local spatial structure in compact visual representations. These representations provide shared perceptual conditions for action generation and future visual prediction. Multi-layer feature fusion is expressed as
\begin{equation}
\mathbf F_t=
\Phi_{\mathrm{fuse}}\!\left(
\mathbf F_t^{(\ell_1)},\ldots,
\mathbf F_t^{(\ell_m)}
\right)
\in\mathbb R^{N_P\times d},
\end{equation}
where \(\mathbf F_t^{(\ell_i)}\) denotes visual features from layer \(\ell_i\). \(\Phi_{\mathrm{fuse}}\) performs feature fusion and dimension mapping, \(N_P\) is the number of fused visual tokens, and \(d\) is the backbone dimension. Features from multiple layers provide both local details and high-level semantic cues.

SVA uses learnable visual queries \(\mathbf Q_v\in\mathbb R^{N_V\times d}\) to aggregate information from current observations. Spiking cross-attention allows the queries to read the fused visual features. Spiking self-attention among queries and a feed-forward network further integrate spatial information and transform channel features. Spiking neurons produce discrete activations within the branches, while continuous residual connections preserve feature amplitude information. A fixed number of visual queries compresses the dense features into \(N_V\) visual tokens, controlling the sequence length for subsequent action--context interaction.

SVA operates over \(T_v\) time-steps. Its continuous outputs and final readout are
\begin{equation}
\begin{aligned}
& \mathbf U_t[k]=
\mathcal A_{\mathrm{spk}}
\!\left(\mathbf Q_v,\mathbf F_t;k\right),\\
& \mathbf V_t=
\mathcal R_{T_v}
\!\left(
\mathbf U_t[1],\ldots,\mathbf U_t[T_v]
\right)
\in\mathbb R^{N_V\times d},
\end{aligned}
\end{equation}
where \(k=1,\ldots,T_v\), \(\mathcal A_{\mathrm{spk}}\) denotes spiking adaptation, and \(\mathcal R_{T_v}\) is the temporal readout operator. Neuronal membrane states are carried across internal time-steps. The output \(\mathbf V_t\) is concatenated with proprioceptive features, language features, and register tokens to form the context \(\mathbf C_t\). The visual encoder remains frozen, while SVA is trained with SpikeWAM. This allows the compact visual representations to support both action generation and future visual prediction.

\subsection{ANN Visual and Language Encoder}

\textbf{DINOv3-B.} We use DINOv3 ViT-B/16 \cite{simeoni2025dinov3} as the ANN baseline in the visual encoder ablation. It contains \(12\) Transformer layers with \(12\) attention heads per layer and a hidden dimension of \(768\). The feed-forward network uses a fourfold channel expansion, and the model has approximately 86M parameters. Input images are divided into non-overlapping \(16\times16\) patches and linearly embedded for global feature interaction. An input of \(224\times224\) produces 196 spatial patch tokens. DINOv3 learns general visual representations through large-scale self-supervised learning. It introduces Gram anchoring to address the degradation of dense features during prolonged training. The Base model used here is distilled from a ViT-7B teacher trained on LVD-1689M \cite{simeoni2025dinov3}. Its features provide both global semantics and local spatial cues for robotic manipulation. In SpikeWAM, we freeze the encoder and use SVA to fuse features from selected layers and map them to the shared backbone dimension. This configuration allows us to compare ANN and spiking visual encoders for robotic control.

\textbf{MiniLM.} We use \texttt{all-MiniLM-L6-v2} \cite{all-minilm-l6-v2} from Sentence Transformers \cite{reimers2019sentence} as the ANN baseline in the language encoder ablation. The model consists of a lightweight bidirectional Transformer, a mean-pooling layer, and a normalization layer. It has approximately 22.7M parameters. The backbone contains 6 Transformer layers with \(12\) attention heads per layer. The hidden dimension is \(384\), the head dimension is \(32\), and the feed-forward dimension is 1536. Each layer models contextual dependencies through multi-head self-attention. A GELU feed-forward network, LayerNorm, and residual connections further update the representations. 

The model is initialized from the pretrained \texttt{MiniLM-L6-H384-uncased} \cite{wang2020minilm,minilm_l6_h384_uncased} checkpoint and further trained on over one billion sentence pairs with a contrastive objective. Using cosine similarities between sentence embeddings, the objective identifies the matching sentence among in-batch candidates. This encourages semantically related texts to have similar representations. The training data include question--answer pairs, title--text pairs, and paraphrases, supporting general sentence-level semantic modeling.

For an input instruction, the Transformer first produces a \(384\)-dimensional contextual representation for each token. The official sentence-embedding pipeline excludes padding tokens through an attention mask, applies mean pooling, and performs \(L_2\) normalization:
\begin{equation}
\bar{\mathbf z}_g=
\frac{
\sum_{i=1}^{N_{\mathcal l}}m_i\mathbf h_i
}{
\sum_{i=1}^{N_{\mathcal l}}m_i
},\
\mathbf z_g=
\frac{
\bar{\mathbf z}_g
}{
\|\bar{\mathbf z}_g\|_2
},
\end{equation}
where \(\mathbf h_i\in\mathbb R^{384}\) is the contextual representation of token \(i\), and \(m_i\in\{0,1\}\) indicates whether the position is valid. The resulting sentence embedding is \(\mathbf z_g\in\mathbb R^{384}\). The standard configuration limits inputs to \(256\) tokens. In the SpikeWAM ablation, we freeze the pretrained language backbone and use a trainable projection to map its text features to the shared backbone dimension. These features provide task semantics for action generation and future visual prediction.

\begin{table}[t]
    \centering
    \vspace{-2mm}
    \caption{SpikeWAM training hyperparameters on LIBERO, RoboTwin~2.0 (RT2), and Meta-World MT50.}
    \vspace{-2mm}
    \label{tab:spikewam_training_hyperparameters}
    \small
    \setlength{\tabcolsep}{2.5pt}
    \renewcommand{\arraystretch}{1.03}

    \begin{tabularx}{\columnwidth}{
        @{}>{\raggedright\arraybackslash}X ccc@{}
    }
        \toprule
        \textbf{Hyperparameter} & \textbf{LIBERO} & \textbf{RT2}
            & \textbf{MT50} \\
        \midrule
        Input size (\(W\times H\)) & \(320\times240\) & \(320\times240\)
            & \(224\times224\) \\
        Cameras & Agent + wrist & Head & Corner2 \\
        State / action dims. & \(9/7\) & \(16/14\) & \(4/4\) \\
        Sampling unit & Frame & Frame & Task/episode \\
        Action chunk length & 16 & 32 & 8 \\
        Future frame offset & 12 & 32 & 12 \\
        Max.\ epochs & 20 & 40 & 50 \\
        Min.\ learning rate & \(5\times10^{-5}\) & \(5\times10^{-5}\)
            & \(2\times10^{-5}\) \\
        Early-stop patience & 8 epochs\textsuperscript{\(\dagger\)}
            & Off & Off \\
    \end{tabularx}\par\nointerlineskip
    \begin{tabularx}{\columnwidth}{
        @{}>{\raggedright\arraybackslash}X l@{}
    }
        \midrule
        \textbf{Shared hyperparameter} & \textbf{Value} \\
        \addlinespace[1pt]
        Image augmentation & Off \\
        Action expert: width / layers / heads & \(768/12/8\) \\
        Training spiking steps & 4 \\
        FP-LIF: init.\ threshold / leak / flow rank & \(0.5/0.8/32\) \\
        Batch size / accumulation steps & \(8/16\) \\
        Base learning rate & \(2\times10^{-4}\) \\
        Weight decay / gradient clip norm & \(10^{-2}/1.0\) \\
        Optimizer betas & \((0.9,0.99)\) \\
        Flow-time sampling & Logit-normal \((\mu=0,\sigma=1)\) \\
        Flow / future feature loss weights & \(1.0/0.5\) \\
        Training seed & 42 \\
        \bottomrule
    \end{tabularx}\par

    \vspace{1pt}
    \parbox{\columnwidth}{\footnotesize\raggedright
        \textsuperscript{\(\dagger\)}LIBERO early stopping requires at
        least 10 training epochs.}
    \vspace{-9mm}
\end{table}

\section{Training Details}

We train SpikeWAM on demonstrations. The action backbone consists of 12 blocks with a hidden dimension of 768, 8 attention heads, and an MLP expansion ratio of 4. The future feature prediction branch uses a four-layer spiking decoder with four attention heads.

The training objective combines action flow matching and future feature prediction. Given a normalized demonstration action chunk \(\mathbf{x}_1\), we sample Gaussian noise \(\mathbf{x}_0 \sim \mathcal{N}(\mathbf{0},\mathbf{I})\) and a flow time \(s=\operatorname{sigmoid}(z)\), where \(z\sim\mathcal{N}(0,1)\). Linear interpolation gives \(\mathbf{x}_s=(1-s)\mathbf{x}_0+s\mathbf{x}_1\), with target velocity \(\mathbf{x}_1-\mathbf{x}_0\). The model predicts the velocity field conditioned on the current observation, proprioceptive state, and task information, collectively denoted by \(\mathbf{c}\). The losses are
\begin{align}
& \mathcal{L}_{\mathrm{flow}}= \operatorname{MSE}_{\mathrm{valid}}\!\left(
    \mathbf{v}_\theta(\mathbf{x}_s,s;\mathbf{c}),
    \mathbf{x}_1-\mathbf{x}_0
    \right),\\
& \mathcal{L}_{\mathrm{future}}= \left\langle
    1-\frac{\widehat{\mathbf{f}}_{i,p}^{\mathsf{T}}\mathbf{f}_{i,p}}
    {\|\widehat{\mathbf{f}}_{i,p}\|_2\,\|\mathbf{f}_{i,p}\|_2}
    \right\rangle_{\mathrm{valid}},\\
& \mathcal{L}= \mathcal{L}_{\mathrm{flow}}+0.5\,\mathcal{L}_{\mathrm{future}}.
\end{align}
Here, \(i\) indexes samples and \(p\) indexes future feature tokens. The predicted and target features are denoted by \(\widehat{\mathbf{f}}_{i,p}\) and \(\mathbf{f}_{i,p}\), respectively. Both losses are averaged over valid positions only. We mask padded actions and future targets beyond the end of each trajectory. All action channels receive equal weight, and no sample weights depend on velocity. The weights for sparsity regularization and the anytime, distillation, and future state losses are set to zero.

We train SpikeWAM with the arctangent (ATan) surrogate gradient and full backpropagation through time (BPTT). The flow-parametric LIF neurons use an initial threshold of 0.5, an initial leak coefficient of 0.8, and a flow conditioning projection of rank 32. The attention and MLP residual gates are both initialized to 0.1. We use soft reset and detach the spike in the reset term while retaining gradients through the neuronal state across time steps. We reinitialize the spiking state at each velocity field evaluation.

For the continuous readout, we aggregate the representations from \(K\) spiking steps using normalized linear weights \(w_k=k/\sum_{j=1}^{K}j\). We then average this aggregate with the representation from the final step. \cref{tab:spikewam_training_hyperparameters} lists the key training hyperparameters.

\section{Benchmark} 

\textbf{LIBERO.} LIBERO \cite{liu2023libero} is a language-conditioned manipulation benchmark for lifelong robot learning and knowledge transfer. It contains \(130\) tasks that require policies to combine visual observations, proprioception, and language instructions. The tasks vary objects, spatial layouts, and goals to assess the learning of scene knowledge and manipulation skills. We evaluate SpikeWAM on four suites: LIBERO-Spatial, LIBERO-Object, LIBERO-Goal, and LIBERO-Long. Each suite contains 10 tasks, giving 40 tasks in total. Spatial varies layouts while keeping the object set unchanged, testing spatial relation understanding. Object varies target objects under similar layouts, testing object recognition and manipulation across objects. Goal changes task goals while largely preserving objects and layouts, testing goal-conditioned behaviors. Long, also known as LIBERO-10, requires longer sequences
of related operations. Each task provides human teleoperation demonstrations, including external and wrist-camera images, proprioceptive states, and language descriptions. We train SpikeWAM on these demonstrations and evaluate each task over \(50\) closed-loop rollouts. We report suite-level and overall average success rates.

\textbf{RoboTwin 2.0.} RoboTwin 2.0 \cite{chen2025robotwin} is a data generation platform and benchmark for bimanual robotic manipulation. It contains \(50\) tasks covering pick-and-place, object handover, stacking, tool use, and articulated-object manipulation. These tasks require coordinated arm movements, appropriate action timing, and precise object interaction. The platform builds on RoboTwin-OD, an object library containing \(731\) instances across \(147\) categories. It combines multimodal language models, expert programs, and simulation feedback to generate demonstrations, with support for multiple dual-arm embodiments. A key feature is structured domain randomization across clutter, lighting, background textures, tabletop height,
and language expressions. Evaluation includes a Clean setting with limited environmental perturbations and a Random setting with changes in clutter, lighting, backgrounds, and tabletop height. These settings assess control under environmental variation. We evaluate SpikeWAM on all \(50\) tasks, using \(50\) rollouts per task in each setting. We report success rates for Clean and Random, along with their average, to assess bimanual manipulation and robustness to environmental changes.

\textbf{Meta-World.} Meta-World \cite{yu2020meta} is a robotic manipulation benchmark for multi-task and meta reinforcement learning. It contains \(50\) distinct tasks designed to study how policies learn multiple behaviors through shared skill structure and adapt to new tasks. The tasks include reaching, pushing, pick-and-place, button pressing, door and drawer operation, and insertion. They differ in motion patterns, contact constraints, and required precision. All tasks use a Sawyer arm and a shared four-dimensional continuous action space. Actions control the three-dimensional displacement of the end-effector and gripper opening or closing. This common interface supports comparisons across tasks. The benchmark provides MT10 and MT50 for multi-task learning, and ML1, ML10, and ML45 for meta-learning. These protocols assess multi-skill learning, within-task adaptation, and adaptation to new tasks. We train SpikeWAM using demonstrations and conduct closed-loop evaluation on all \(50\) tasks. Each task is evaluated over \(50\) rollouts, with completion determined by the environment-defined success conditions. Following the difficulty grouping adopted in this work, we report success rates for the Easy, Medium, Hard, and Very Hard groups, together with the average, to assess control performance across task difficulty levels.

\begin{table}[t]
    \centering
    \caption{Unitree G1 model and simulation settings in mjlab \cite{zakka2026mjlablightweightframeworkgpuaccelerated}.}
    \vspace{-2mm}
    \label{tab:g1_simulation_parameters}
    \small
    \setlength{\tabcolsep}{4pt}
    \renewcommand{\arraystretch}{1.12}

    \begin{tabularx}{\columnwidth}{
        @{}l>{\raggedright\arraybackslash}X@{}
    }
        \toprule
        \textbf{Parameter} & \textbf{Configuration} \\
        \midrule
        Robot model & Unitree G1 (29-DoF variant) \\
        Actuated joints & 29: 6 per leg, 7 per arm, and 3 at the waist \\
        Nominal model mass & \(33.34\,\mathrm{kg}\)\textsuperscript{*} \\
        Base configuration & Fixed for Raise; floating for Walk-to-Stop,
        Jog, and Basic Dance \\
        Base degrees of freedom & 0 (fixed) or 6 (floating) \\
        \midrule
        Physics backend & MuJoCo Warp \\
        Physics time step & \(5\,\mathrm{ms}\) (\(200\,\mathrm{Hz}\)) \\
        Control decimation & 4 physics steps per control update \\
        Control interval & \(20\,\mathrm{ms}\) (\(50\,\mathrm{Hz}\)) \\
        \bottomrule
    \end{tabularx}

    \vspace{2pt}
    \parbox{\columnwidth}{\footnotesize
        \textsuperscript{*}Sum of link masses in the upstream mjlab
        G1 MJCF asset.}
    \vspace{-1cm}
\end{table}

\begin{table*}[t]
    \centering
    \caption{Humanoid simulation results for 10 rollout per task. All rollouts met their respective task success criteria without falling. Durations are measured in simulation time.}
    \vspace{-2mm}
    \label{tab:humanoid_simulation_details}
    \small
    \setlength{\tabcolsep}{5pt}
    \renewcommand{\arraystretch}{1.1}

    \begin{tabularx}{\textwidth}{
        @{}lrr
        >{\raggedright\arraybackslash}X
        >{\raggedright\arraybackslash}X@{}
    }
        \toprule
        \textbf{Task} &
        \textbf{Time (s)} &
        \textbf{Steps} &
        \textbf{Goal or tracking error} &
        \textbf{Motion and terminal behavior} \\
        \midrule

        Raise &
        6.00 & 300 &
        Final palm-to-target distance: 0.24 cm &
        Target reached with a fixed base \\

        Walk-to-Stop &
        12.00 & 600 &
        Linear velocity RMSE: 0.097 m/s (walk),
        0.021 m/s (stop) &
        Forward travel: 0.749 m vs.\ 1.144 m commanded\newline
        Final linear speed: \(1.15 \times 10^{-3}\) m/s \\

        Jog &
        4.88 & 244 &
        Joint-angle RMSE: 0.060 rad\newline
        Body-position RMSE: 1.26 cm\newline &
        Mean speed: 1.22 m/s; forward travel: 5.75 m\newline
        9 flight phases; 10 alternating support switches \\

        Basic Dance &
        15.42 & 771 &
        Joint-angle RMSE: 0.062 rad\newline
        Body-position RMSE: 1.74 cm\newline &
        Stable finish achieved\newline
        Peak terminal speeds: 0.039 m/s (linear),
        0.252 rad/s (angular) \\
        \bottomrule
    \end{tabularx}
    \vspace{-2mm}
\end{table*}

\section{Humanoid Robot Simulation Details}

\textbf{Simulation Environment and Tasks.} We build a Unitree G1 (\cref{tab:g1_simulation_parameters}) simulation environment in mjlab \cite{zakka2026mjlablightweightframeworkgpuaccelerated} to evaluate SpikeWAM for humanoid control. The model has 29 actuated joints and uses the MuJoCo-Warp backend for GPU-parallel physics simulation. The simulation time step is 0.005 s, corresponding to 200 Hz. Control actions are updated every four simulation steps, giving a control period of 0.02 s, or 50 Hz. We consider four tasks: raising a hand toward a target (raise), walking (walk), jogging (jog), and basic dance. Raise uses a fixed-base model and requires the right hand to approach a specified target. Walk, jog, and basic dance use floating-base models to assess periodic gait generation, jogging, and coordinated multi-stage whole-body motion, respectively.

\textbf{Reference Motions and Expert Demonstrations.} For jog and basic dance, we follow a reference-motion–PPO-expert–imitation-learning \cite{carroll2026scdplearninghumanoidlocomotion,tessler2024maskedmimicunifiedphysicsbasedcharacter,he2025hoverversatileneuralwholebody} pipeline. Reference motions are converted into joint configurations, base positions, and velocity sequences compatible with the G1 model, then resampled to 50 Hz. PPO experts are trained to track these motions while maintaining balance in simulation. Walk uses a velocity-command-conditioned PPO expert, whereas raise uses a built-in joint-space position controller to generate demonstrations. The default PPO configuration runs 2,048 parallel environments per GPU, giving 8,192 environments across four GPUs. The locomotion expert is trained for 10,000 iterations, while the jog and basic dance experts are each trained for 30,000 iterations. Under the default collection budget, the unified script collects 400 successful demonstrations for each configuration: reach, locomotion, jog, and basic dance. The reach configuration alternates between raise and reach, yielding 200 raise demonstrations. The locomotion configuration provides 80 walk demonstrations. Jog and basic dance each have 400 task-specific demonstrations.

\textbf{SpikeWAM Training and Closed-Loop Execution.} The student policy predicts expert action sequences from robot state histories and task conditions. Raise and walk use four consecutive state frames, while jog and basic dance use ten. Adjacent frames are separated by 0.02 s. For jog and basic dance, each reference segment contains ten samples at frame offsets \([0, 1, 2, 3, 5, 8, 12, 18, 25, 35]\) relative to the current time. These samples include the current reference frame and future frames, with a maximum lookahead of 0.70 s. We train the spiking action-generation backbone using flow matching to map Gaussian noise to demonstrated action sequences. Action targets follow the same environment control interface used by the experts. During closed-loop execution, SpikeWAM predicts an eight-step action sequence but executes only the first action. It then receives an updated robot state and replans, continuously using observation feedback to adjust subsequent actions.

\textbf{Evaluation and Visualization.} We evaluate task completion, reference-motion tracking, and body stability through closed-loop rollouts. By default, the unified script runs 40 evaluation episodes per configuration, distributed across the available GPUs. Without a scene-specific override, the reach configuration includes 20 raise episodes, and the locomotion configuration includes eight walk episodes. Jog and basic dance are each evaluated over 40 episodes. For raise, we examine how the right hand approaches the target. For walk and jog, we inspect alternating leg support, swing motion, foot placement, and trunk posture. For basic dance, we examine transitions between motion phases and support and posture stability after the reference motion ends. As shown in \cref{tab:humanoid_simulation_details}, SpikeWAM met the task-specific success criteria without falling in all rollouts per task across Raise, Walk (Walk-to-Stop), Jog, and Basic Dance. Qualitative results (\cref{fig:humanoid simulation}) are presented through keyframes covering the complete execution.

\section{Ablation Study Settings}
\label{supp: ablation settings}

\textbf{Evaluation protocol.} We conduct ablation studies on LIBERO-Spatial, LIBERO-Object, LIBERO-Goal, and LIBERO-Long, covering 40 tasks. Each task is evaluated over 50 closed-loop rollouts. We report the mean success rate across the four suites. Within each comparison, we keep the training data, optimization schedule, action horizon, and evaluation protocol unchanged. Ablated variants are trained separately; components are not simply disabled at evaluation time.

\textbf{Multimodal encoders.} We compare four combinations of two visual encoders, DINOv3-B and SVE, and two language encoders, all-MiniLM-L6-v2 and SpikeBERT. All pretrained encoders remain frozen during policy training. Their features are mapped to the shared backbone dimension through trainable projections, with input dimensions adjusted to match each encoder. The SVA output token count and SpikingDiT configuration remain unchanged. SVE with SpikeBERT is the default configuration used in the main experiments and the remaining ablations.

\textbf{Neuron dynamics.} We compare vanilla LIF, static learnable LIF, flow-dependent retention only, flow-dependent threshold only, and the complete FP-LIF. Vanilla LIF uses fixed neuronal parameters, while learnable LIF allows static parameters to be optimized without flow-time conditioning. The two partial variants condition either membrane retention or the firing threshold on flow time, leaving the other independent of flow time. FP-LIF conditions both parameters. All variants use the same spiking time-step budget, reset mechanism, surrogate gradient, and continuous readout. Flow-time embeddings and residual gates in SpikingDiT remain active, isolating the effect of flow-parametric neuronal dynamics.

\textbf{Bidirectional attention.} We retain future supervision and compare the full bidirectional design with a unidirectional variant. The latter prevents context queries from accessing action keys and values, thereby blocking action-to-context information flow. Actions can still access context, and within-group interactions remain available. Shared projections, attention heads, and the remaining backbone structure are unchanged.

\textbf{Future supervision.} We retain bidirectional attention and compare joint training with action-only training. For the latter, we set the future prediction loss weight to zero while preserving the decoder architecture and action-learning objective. Thus, future prediction no longer provides training gradients to the shared backbone. The complete model serves as the common reference for the attention and supervision ablations.

\section{Energy Consumption Analysis Details}

Following \cite{wang2026spike}, we estimate the theoretical inference energy of SpikeWAM and the baselines by counting multiply--accumulate operations (MACs) and accumulate operations (ACs). Convolutions and linear projections with continuous-valued inputs are counted as MACs. Examples include the first convolution of the visual encoder and the query, key, and value projections in SpikingDiT that receive continuous features. For convolutions and linear projections with binary spike inputs, only nonzero spikes trigger weight accumulation. We count these synaptic updates and spike-driven attention aggregation as ACs.

Let \(M_{\ell,t}\) denote the dense MAC count of spiking operator \(\ell\) at its \(t\)-th execution. The input firing rate \(r_{\ell,t}\) is the fraction of nonzero elements in its input spike tensor. If the operator runs \(T_\ell\) times during inference, its synaptic operation (SOP) count is estimated as
\begin{equation}
    \mathrm{SOP}_{\ell}
    \approx \sum_{t=1}^{T_\ell} M_{\ell,t}\,r_{\ell,t}.
\end{equation}
For fixed tensor shapes, this reduces to
\(\mathrm{SOP}_{\ell} \approx T_\ell M_\ell \bar{r}_\ell\),
where \(M_\ell\) is the dense MAC count per execution and \(\bar{r}_\ell\) is the mean input firing rate across executions. If the dense count already includes all executions, it is scaled by \(\bar{r}_\ell\) without an additional factor of \(T_\ell\).

For SpikeWAM, we count operations in the visual and language encoders, SpikingDiT, and output readouts according to their actual execution counts. For each velocity-field evaluation during flow integration, we sum the operations over the internal spiking steps that are executed. Cached features incur encoding costs only when they are computed. The future prediction branch is counted only if it runs during inference. Training targets and loss computations are excluded.

Let \(N_{\mathrm{MAC}}\) and \(N_{\mathrm{AC}}\) denote the total MAC and AC counts, respectively. We use the reference energy costs for 32-bit arithmetic in 45\,nm technology: \(e_{\mathrm{MAC}} = 4.6\,\mathrm{pJ}\) and \(e_{\mathrm{AC}} = 0.9\,\mathrm{pJ}\) \cite{yao2023spike}. The theoretical inference energy of SpikeWAM is then
\begin{equation}
    \widehat{E}_{\mathrm{SpikeWAM}}
    = e_{\mathrm{AC}} N_{\mathrm{AC}}
    + e_{\mathrm{MAC}} N_{\mathrm{MAC}}.
\end{equation}
This estimate covers the counted arithmetic operations and excludes memory access, data movement, and other non-synaptic overhead.

\section{Additional Qualitative Results}

\begin{figure*}[t]
    \centering  
    \includegraphics[width=\linewidth]{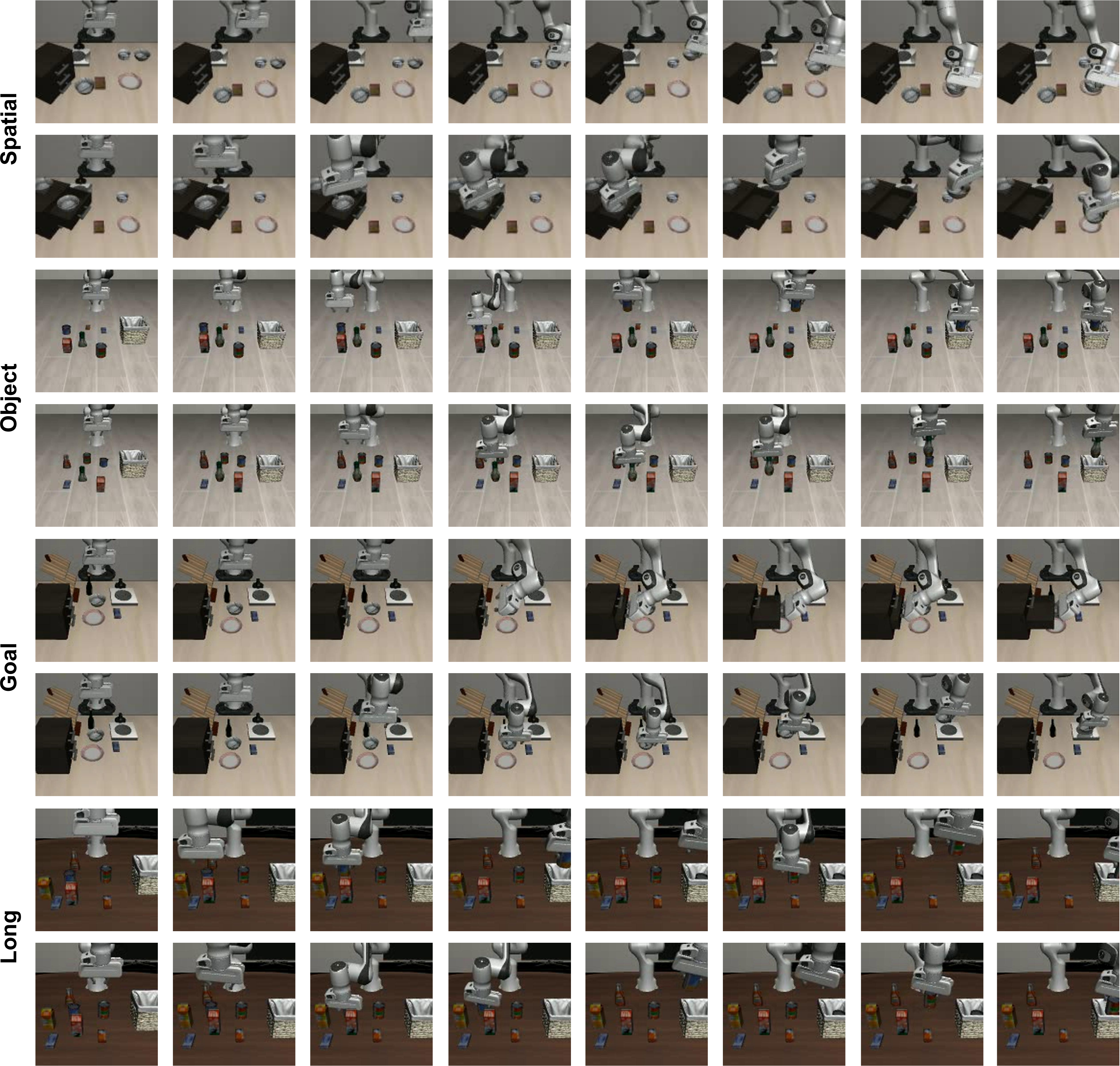}  
    \vspace{-5mm}
    \caption{Qualitative visualization of LIBERO \cite{liu2023libero} benchmark.}
    \label{fig:qualitative visualization of libero}
    \vspace{-5mm}
\end{figure*}

\begin{figure*}[t]
    \centering  
    \includegraphics[width=\linewidth]{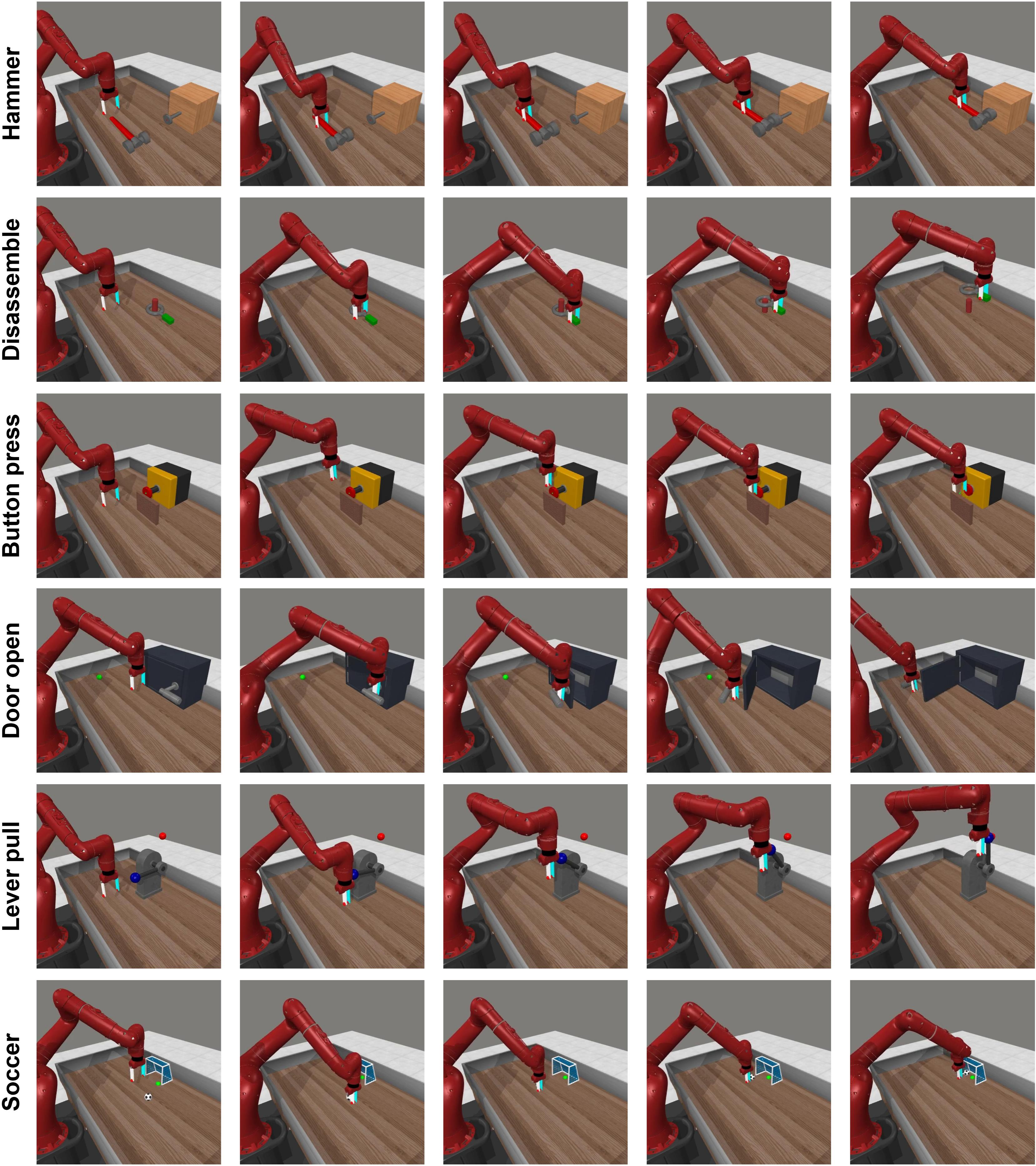}  
    \vspace{-5mm}
    \caption{Qualitative visualization of Meta-World \cite{yu2020meta} benchmark.}
    \label{fig:qualitative visualization of meta-world}
    \vspace{-5mm}
\end{figure*}

\begin{figure*}[t]
    \centering  
    \includegraphics[width=\linewidth]{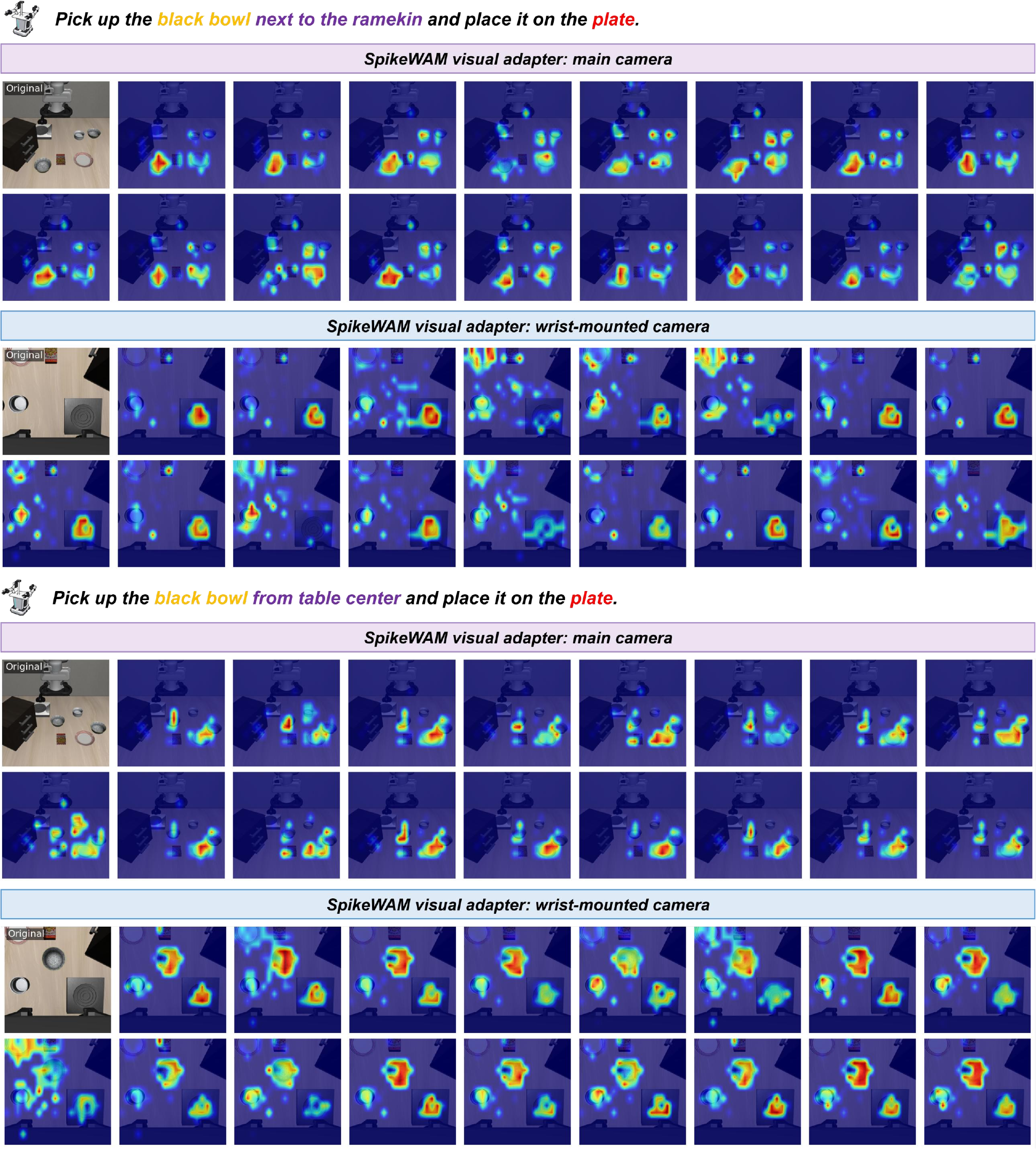}  
    \vspace{-5mm}
    \caption{Spatial response heatmaps of SpikeWAM's Spiking Visual Adapter in different tasks.}
    \label{fig:visual adapter full}
    \vspace{-5mm}
\end{figure*}

This section presents additional visualizations of task execution and visual representations to complement the quantitative evaluation in the main paper. We show SpikeWAM’s execution sequences on representative tasks from LIBERO (\cref{fig:qualitative visualization of libero}), RoboTwin 2.0 (\cref{fig:qualitative visualization of robotwin}), and Meta-World (\cref{fig:qualitative visualization of meta-world}), covering single-arm manipulation, bimanual coordination, and diverse object interactions. Key stages, including grasping, transport, and placement, illustrate transitions between actions and the task completion process. We also provide response heatmaps from the Spiking Visual Adapter under different task instructions (\cref{fig:visual adapter full}), showing spatial responses across object regions, local boundaries, and scene structures. These results offer further qualitative insight into SpikeWAM’s closed-loop control behavior and visual representations.

\section{Conclusion and Limitations}

In this work, we introduce SpikeWAM, which uses a shared spiking backbone to jointly generate continuous actions and predict future visual features. We evaluate its manipulation performance and computational cost on LIBERO, RoboTwin 2.0, and Meta-World. We also demonstrate its feasibility for humanoid control in four simulated tasks: arm raising, walking to a stop, jogging, and basic dancing. Due to limited access to hardware, our evaluation focuses on simulation. It remains unclear how well SpikeWAM handles sensor noise, actuator delays, and contact variations on physical robots. Future visual supervision uses a fixed time offset, and we have yet to test whether longer-horizon predictions improve planning and control in tasks with multiple stages. Future work will further evaluate SpikeWAM on physical robots.


\end{document}